\documentclass[10pt,letterpaper]{article}
\ifdefined\pdfminorversion
\fi
\usepackage[T1]{fontenc}
\usepackage{times}
\usepackage{amsmath,amssymb,amsthm}
\usepackage{graphicx,booktabs,adjustbox,multirow,float,placeins,caption,enumitem}
\usepackage[authoryear,round]{natbib}
\setcitestyle{citesep={;},aysep={,},yysep={;}}
\usepackage{preprint}
\usepackage[hidelinks,bookmarksnumbered]{hyperref}
\newtheorem{proposition}{Proposition}

\title{DiffContext: Learning Adaptive Budgets for Risk-Controlled Context Compression}
\author{Yixiang Tang\textsuperscript{1}\qquad Qi Hao\textsuperscript{1}\qquad Yanjie Fu\textsuperscript{2}\qquad Pengyang Wang\textsuperscript{1,}\thanks{Corresponding author.}}
\newcommand{\PaperAffiliation}{%
  \textsuperscript{1}State Key Laboratory of Internet of Things for Smart City, Department of Computer Science,\\
  Faculty of Information Science and Computing, University of Macau\\
  \textsuperscript{2}Faculty of Information Science and Computing, University of Macau}
\newcommand{\PaperEmail}[1]{\href{mailto:#1}{\texttt{#1}}}
\newcommand{\PaperContacts}{%
  \PaperEmail{mc55064@um.edu.mo}\quad
  \PaperEmail{qihao@um.edu.mo}\quad
  \PaperEmail{yanjiefu@um.edu.mo}\quad
  \PaperEmail{pywang@um.edu.mo}}
\date{}
\hypersetup{pdftitle={DiffContext: Learning Adaptive Budgets for Risk-Controlled Context Compression},pdfauthor={Yixiang Tang, Qi Hao, Yanjie Fu, Pengyang Wang}}

\begin{document}
\maketitle

\begin{abstract}
Context compression can reduce language model inference costs, but a fixed retention budget may discard essential evidence in one input while retaining redundant passages in another.
We introduce \textbf{Diff}erentiated \textbf{Context} Compression (\textbf{DiffContext}), a controller that selects a budget for each input while keeping the compressor and task model frozen.
We define harm as a drop in task utility beyond a specified tolerance relative to full-context inference.
DiffContext uses offline task feedback to estimate harm and token cost across budgets and construct candidate policies.
It then tests the policies in a fixed order on independent calibration data, reverting to full context if none passes.
When calibration inputs are sampled i.i.d.\ from the deployment distribution, this procedure provides a finite-sample guarantee on the population harm rate.
At deployment, each input requires at most one compressor call and one task-model call.
Across twelve configurations spanning three datasets and five compressors, mean task-model token savings on the original budget grid increase from 3.61\% for certified fixed budgets to 12.14\% for DiffContext under the same 10\% limit on the harm rate.
\end{abstract}

\section{Introduction}
\label{sec:introduction}

Long contexts enable language models to integrate evidence across passages for retrieval-augmented question answering~\citep{tan2023reimagining,rau2024bergen,yue2025inference} and document understanding~\citep{bai2024longbench}, but increase the token cost of inference~\citep{mu2023learning,zhang2025long}.
Context compression reduces this cost by removing or summarizing input content~\citep{li2025prompt,liskavets2025prompt}.
However, compression may also discard evidence required for the task and thereby degrade downstream performance~\citep{nagle2024fundamental}.

\begin{figure*}[!t]
    \centering
    \KeepFigureTransparency
    \includegraphics[width=\linewidth]{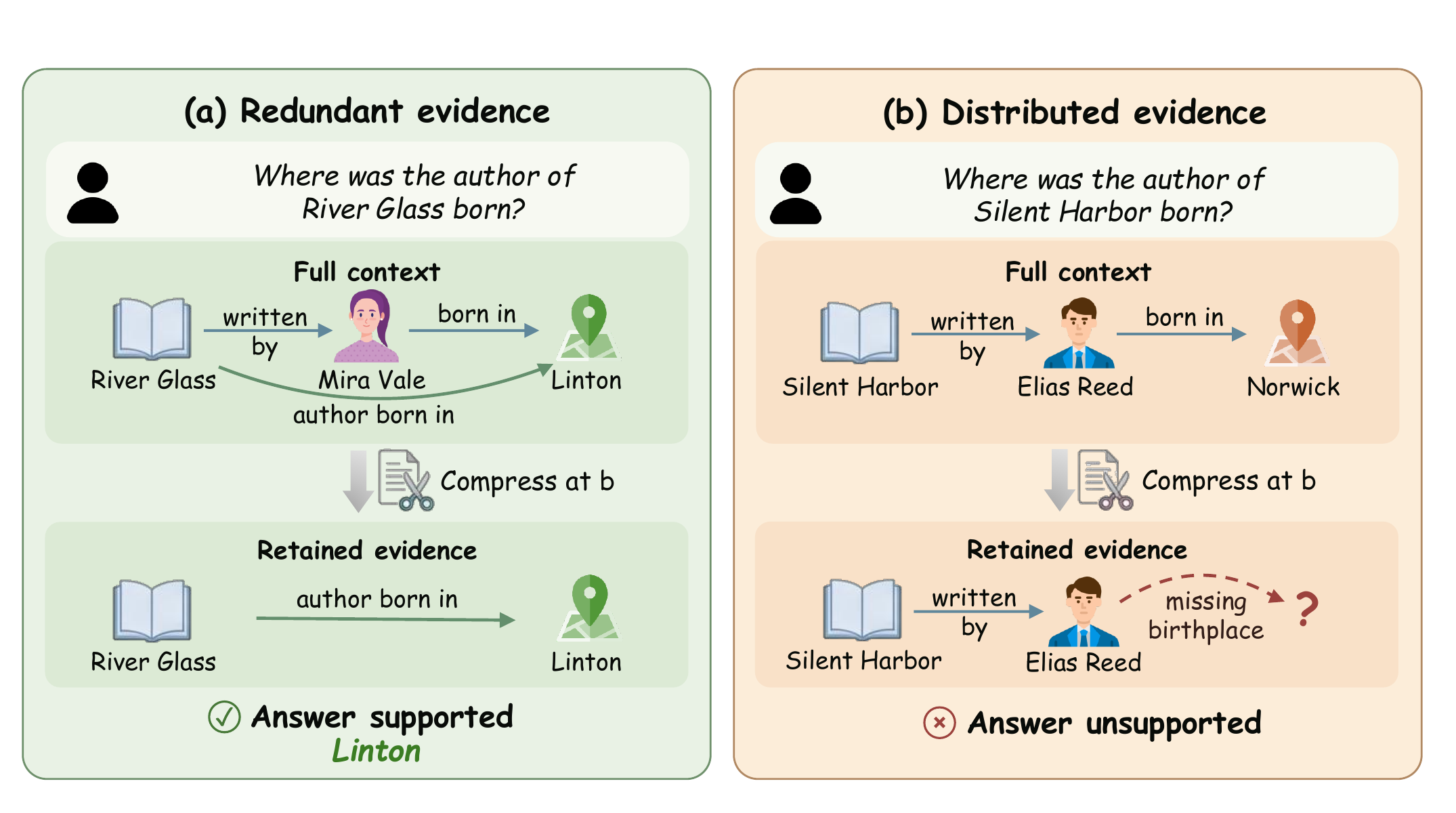}
    \caption{
        \textbf{The same retention budget can affect inputs differently.}
        Schematic examples using the same frozen compressor $G$
        and retention budget $b$.
        (a) Redundant evidence allows the compressed context
        to retain the information needed to answer the question.
        (b) Compression removes a necessary link between
        distributed facts, leaving insufficient evidence
        to answer the question.
    }
    \label{fig:compression-regimes}
\end{figure*}

A retention budget specifies how much context a compressor should preserve, but the amount needed for the task varies across inputs.
As illustrated in Figure~\ref{fig:compression-regimes}, repeated evidence can allow substantial compression, whereas removing a necessary link between facts from different passages may make an input unanswerable.
Applying one budget across inputs can therefore discard essential evidence in some cases while retaining unnecessary content in others, motivating adaptive budget selection.

LongLLMLingua prioritizes content according to its relevance to the question~\citep{jiang2024longllmlingua}, while AdaComp predicts how many retrieved documents are needed to answer a query~\citep{zhang2024adacomp}.
Building on this input-dependent perspective, we study budget policies for existing compressors under an explicit task-risk requirement.
The challenge is to make these decisions from the input, before the resulting task outcome is available.
Directly comparing budgets for each new input would require repeated task-model calls, potentially offsetting the savings.

We introduce \textbf{Diff}erentiated \textbf{Context} Compression (\textbf{DiffContext}), a task-aware, plug-in budget controller for compressors with adjustable retention budgets.
Its design separates content selection from budget allocation: the compressor determines what to retain, while the controller learns how much to request from offline task feedback.
With the compressor and task model frozen, we seek to reduce expected token cost while keeping the population frequency of harm below a prescribed limit.
Here, harm denotes a utility drop beyond a specified tolerance relative to full-context inference.
For each compressor--task configuration, offline evaluations across budgets support a harm predictor and a token-cost estimator, whose scores generate a finite family of input-dependent policies with different risk--cost preferences.

Because predicted harm alone does not ensure risk control, DiffContext certifies the frozen candidate policies on independent calibration data through Learn then Test fixed-sequence testing~\citep{angelopoulos2025learn}.
Under i.i.d.\ calibration and deployment sampling, the selected policy satisfies the population-harm limit with a finite-sample guarantee, even when harm varies non-monotonically across budgets.
Full context provides a fallback if no candidate passes.
Once calibrated, the controller selects a budget from each input's features, followed by at most one compressor call and one task-model call.

Our main contributions are:
\begin{itemize}[leftmargin=*]
    \item We formulate task-aware budget allocation as a modular decision layer over existing compressors. Learning from offline task feedback, DiffContext adapts retention budgets to individual inputs while keeping the compressor and task model frozen.
    \item We integrate learned budget allocation with independent policy certification, providing a finite-sample population-harm guarantee under i.i.d.\ calibration and deployment sampling. This design accommodates prediction errors and non-monotonic compression effects.
    \item We conduct extensive experiments on three datasets across five compression backbones, covering twelve dataset--compressor configurations. The results show that DiffContext recovers token savings where certified fixed budgets revert to full context, demonstrating the benefit of adaptive allocation under a common harm-frequency constraint.
\end{itemize}

\section{Problem Formulation}
\label{sec:problem}

We consider a task instance $x=(q,C,y)\sim\mathcal{D}$, where $q$ is the query, $C$ is the full context, and $y$ is the reference answer used for offline training and evaluation.
Given a frozen compressor $G$ and task model $M$, we seek a policy that chooses how much context to retain for each input $(q,C)$.
The policy $\pi$ maps $(q,C)$ to a retention budget $b\in\mathcal{B}$, where $\mathcal{B}\subset(0,1]$ is a finite budget set containing the full-context action $b=1$.

For a selected budget $b=\pi(q,C)$, the compressor produces the context passed to the task model.
Smaller budgets request less retained content, whereas $b=1$ uses the full context directly.
Thus, the resulting context and prediction are
\begin{equation}
    C_b=
    \begin{cases}
        G(q,C;b), & b<1,\\
        C, & b=1,
    \end{cases}
    \qquad
    \hat{y}_b=M(q,C_b).
    \label{eq:compressed_prediction}
\end{equation}

\paragraph{Compression-induced harm.}
To assess the effect of compression, we compare its utility with that of the same task model given the full context.
Let $u(x,b)=\operatorname{Eval}(\hat{y}_b,y)\in[0,1]$ denote task utility at budget $b$.
Compression causes harm when the utility loss exceeds a tolerance $\epsilon\geq0$:
\begin{equation}
    \Delta u(x,b)=[u(x,1)-u(x,b)]_+,
    \qquad
    h_\epsilon(x,b)=\mathbf{1}\{\Delta u(x,b)>\epsilon\}.
    \label{eq:compression_harm}
\end{equation}
This definition gives $h_\epsilon(x,1)=0$ because full context is the reference.
For compressed actions, we allow harm to vary arbitrarily with the retention budget.
Applying a policy to the input population then gives the harm rate
\begin{equation}
    R_\epsilon(\pi)
    =
    \mathbb{E}_{x\sim\mathcal{D}}
    \left[
        h_\epsilon\bigl(x,\pi(q,C)\bigr)
    \right].
    \label{eq:population_harm}
\end{equation}

\paragraph{Risk-constrained budget selection.}
Our goal is to reduce token cost while keeping this harm rate below a prescribed limit.
Let $c_{\mathrm{tok}}(x,b)$ be the task model's total input and output token count at budget $b$, normalized by its count under full-context inference for the same instance.
Thus, $c_{\mathrm{tok}}(x,1)=1$.
For policy class $\Pi$ and risk limit $\alpha\in(0,1)$,
the objective is
\begin{equation}
    \begin{aligned}
        \min_{\pi\in\Pi}\quad&
        \mathbb{E}_{x\sim\mathcal{D}}
        \left[
            c_{\mathrm{tok}}\bigl(x,\pi(q,C)\bigr)
        \right]\\
        \text{subject to}\quad&
        R_\epsilon(\pi)\leq\alpha.
    \end{aligned}
    \label{eq:risk_constrained_objective}
\end{equation}
Here, $\epsilon$ specifies how much utility loss constitutes harm, while $\alpha$ limits how frequently that harm may occur.
The policy class includes $\pi_{\mathrm{full}}(q,C)=1$, providing a feasible fallback with zero compression-induced harm.

\section{DiffContext}
\label{sec:method}

\begin{figure*}[!t]
    \centering
    \KeepFigureTransparency
    \includegraphics[width=\linewidth]{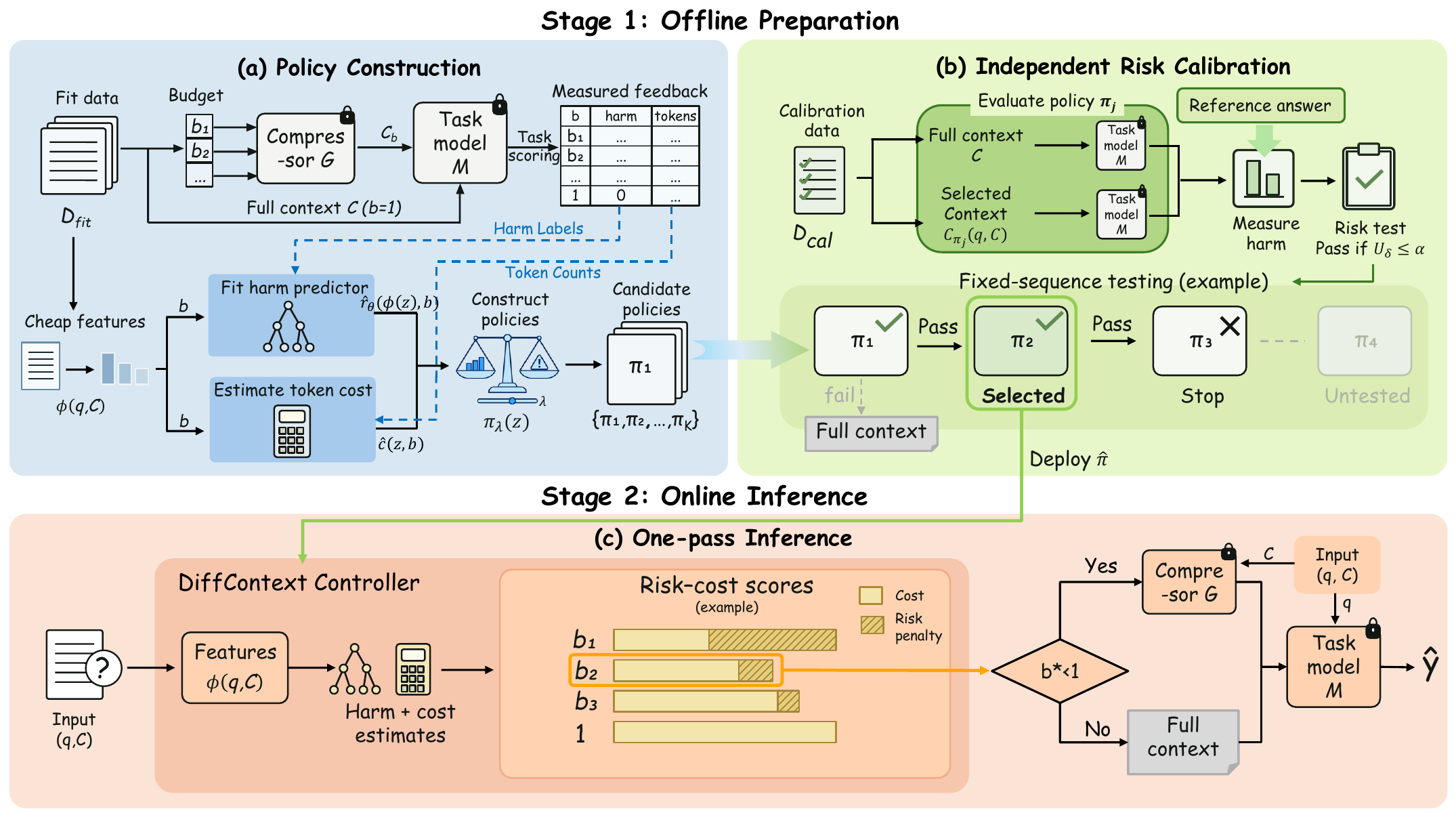}
    \caption{
    \textbf{Overview of DiffContext}.
    Offline preparation comprises (a) policy construction and (b) independent risk calibration; (c) shows one-pass online inference. In (b), testing stops at the first failure and selects the last passing policy, with full context as the fallback if none passes.
    Lock icons indicate the frozen compressor $G$ and task model $M$.
    }
    \label{fig:framework}
\end{figure*}

DiffContext selects a retention budget before task inference while keeping the compressor and task model frozen.
As illustrated in Figure~\ref{fig:framework}, it separates the use of task feedback from deployment through offline preparation and online inference.
Offline evaluations at multiple budgets record task outcomes and token costs relative to full-context inference.
These observations support a harm predictor and a cost estimator, whose scores are used to construct input-dependent candidate policies.
The candidate policies are fixed before independent calibration assesses their harm and selects one for deployment.
For a new input, the selected policy scores the available budgets using input features and chooses how much context to retain.
The task model then receives either the full context or the output of one call to the frozen compressor.

\subsection{Offline Budget Scoring}
\label{sec:offline_learning}

Let $z=(q,C)$ denote the query and context available when a budget is chosen, and let $x=(z,y)$ include the reference answer available during offline evaluation. To choose a budget before compression, DiffContext evaluates the available budgets on a fit split $\mathcal{D}_{\mathrm{fit}}$, recording task outcomes and realized token costs alongside the full-context reference. These observations support a harm predictor $\hat{r}_\theta(\phi(z),b)$ and a cost decision score $\hat{c}(z,b)$; neither uses $y$ at deployment.

\paragraph{Harm estimation.}
To score the compressed budgets, DiffContext feeds input and budget features into a shared classifier. Input features include context length, query length, and lexical overlap; budget features include the requested retention ratio and length proxies. The classifier is trained on binary labels $\widetilde{h}_i(b)$ stored with the fit evaluations, and a Platt map is fitted to out-of-fold scores on the same split. In six QA configurations, the fit labels encode drops in binary
answer correctness, whereas calibration evaluates the F1-drop event in Eq.~\ref{eq:compression_harm}.
Full context receives predicted harm zero because it is the
reference action.
Appendix~\ref{app:label_diagnostics} reports label agreement and
a nested comparison of the two supervision targets within the fit split.

\paragraph{Cost estimation.}
Alongside harm, budget selection must account for the cost savings available from each action. Let $L_q$ denote the query-token count and $L_C$ the sum of context-unit token counts. The requested retained context length gives an initial approximation of normalized input length:
\begin{equation}
    a(z,b)
    =
    \frac{L_q+bL_C}{L_q+L_C}.
    \label{eq:base_cost_estimate}
\end{equation}
Since this approximation may differ from realized token cost, we use the offline observations to fit a median residual for each budget:
\begin{equation}
    d_b
    =
    \operatorname{median}_{x\in\mathcal{D}_{\mathrm{fit}}}
    \left[
        c_{\mathrm{tok}}(x,b)-a(z,b)
    \right].
    \label{eq:cost_residual}
\end{equation}
We apply a scaling fixed on the fit split to the corrected estimate $a(z,b)+d_b$, yielding $\hat{c}(z,b)$. This scaled value is used to rank budget actions; actual token savings are evaluated from realized $c_{\mathrm{tok}}$, not from the scaled score. Appendix~\ref{app:implementation} gives the feature, model-selection, and scaling details.

\subsection{Risk--Cost Policy Construction}
\label{sec:policy_construction}

Using these scores, DiffContext selects budgets by minimizing a weighted combination of estimated cost and predicted harm. For a risk weight $\lambda\geq0$, we define
\begin{equation}
    \pi_\lambda(z)
    =
    \arg\min_{b\in\mathcal{B}}
    \left[
        \hat{c}(z,b)
        +
        \lambda\hat{r}_\theta(\phi(z),b)
    \right].
    \label{eq:lagrangian_policy}
\end{equation}
Although a policy uses the same weight for all inputs, their different scores can lead to different budget choices. Meanwhile, full context enters the comparison with zero predicted harm, allowing the policy to retain all content when appropriate. By comparing budget scores directly, the rule also accommodates non-monotone predicted risks across retention levels.

Different values of $\lambda$ express different risk--cost preferences, but not every weight produces a new budget decision. For a given input, the selected action can change only where two budget scores intersect. We therefore use these intersections to construct a finite candidate family. For budgets $b$ and $b'$ with unequal predicted risks, the intersection is
\begin{equation}
    \lambda_{b,b'}(z)
    =
    \frac{
        \hat{c}(z,b')-\hat{c}(z,b)
    }{
        \hat{r}_\theta(\phi(z),b)
        -
        \hat{r}_\theta(\phi(z),b')
    }.
    \label{eq:lambda_breakpoints}
\end{equation}
The positive finite intersections on fit inputs partition the weight range into intervals with unchanged fit-set decisions in their interiors. Using out-of-fold fit scores, we choose representative weights, remove policies with identical fit-set actions, and order the remaining candidates by decreasing measured fit cost. The selected classifier is refitted on all fit inputs while retaining the fitted Platt map. Each ordered candidate weight, the refitted predictor, the cost estimator, and the tie-breaking rule together define a final policy function $(\pi_1,\ldots,\pi_K)$. We freeze these functions and their order before examining calibration data. Calibration and deployment evaluate the same final functions, rather than the out-of-fold fit decisions. The order reflects \emph{fit-set} savings; it does not assert monotone population costs. Appendix~\ref{app:fit_policy} gives the construction details.

\subsection{Independent Risk Calibration}
\label{sec:risk_calibration}

Once the final candidate functions and their order are fixed, we evaluate their formal harm events on a calibration set $\mathcal{D}_{\mathrm{cal}}$ independent of the fit data~\citep{angelopoulos2024conformal,angelopoulos2025learn}.
For policy $\pi_j$, the number of harm events across the $n=|\mathcal{D}_{\mathrm{cal}}|$ inputs is
\begin{equation}
    m_j
    =
    \sum_{x_i\in\mathcal{D}_{\mathrm{cal}}}
    h_\epsilon\bigl(x_i,\pi_j(z_i)\bigr).
    \label{eq:calibration_harm_count}
\end{equation}
Each calibration input is evaluated at the budget assigned by $\pi_j$, so the harm count summarizes the policy's input-dependent decisions across the calibration set.
The resulting certificate applies to this complete decision rule, including its full-context choices, which contribute zero compression-induced harm.
From this count, we compute the one-sided Clopper--Pearson upper bound $U_\delta(m_j,n)$ at confidence level $1-\delta$.
A candidate passes when $U_\delta(m_j,n)\leq\alpha$.
Fixed-sequence testing evaluates candidates in the predetermined order and stops at the first failure~\citep{angelopoulos2025learn}.
We select the last passing policy, or fall back to full context if none passes.

\begin{proposition}[Fixed-sequence risk control]
\label{prop:risk_certificate}
Suppose the candidate policy sequence is fixed independently of the calibration data and calibration instances are sampled i.i.d.\ from the deployment distribution.
The selected policy $\hat{\pi}$ satisfies
\begin{equation}
    \Pr_{\mathcal{D}_{\mathrm{cal}}}
    \left[
        R_\epsilon(\hat{\pi})\leq\alpha
    \right]
    \geq 1-\delta.
    \label{eq:selected_policy_guarantee}
\end{equation}
\end{proposition}

Selecting an unsafe policy requires the first policy with risk above $\alpha$ to pass its test, an event with probability at most $\delta$.
Thus, fixed-sequence testing requires neither monotone policy risks nor independent tests.
The upper-bound definition and full proof appear in Appendix~\ref{app:calibration_proof}.

\paragraph{Deployment.}
After calibration, DiffContext computes predictor and decision-cost scores from each new input $z$ and selects $b^*=\hat{\pi}(z)$.
If $b^*<1$, the compressor produces the corresponding context; otherwise, the full context is used directly.
The task model then generates its output from that context.
Because budget comparison uses these scores before task inference, each input requires at most one compressor call and one task-model call.

\section{Experiments}
\label{sec:experiments}

To assess whether DiffContext reduces token costs while controlling compression-induced harm, we address the following four research questions:
\begin{itemize}
    \item \textbf{RQ1:} How much compression does DiffContext retain under different risk limits?
    \item \textbf{RQ2:} How does adaptive budget selection compare with fixed budgets?
    \item \textbf{RQ3:} What does independent risk certification contribute to adaptive budget selection?
    \item \textbf{RQ4:} Do token savings reduce task-model expenditure after fit-label costs are amortized?
\end{itemize}

\subsection{Experimental Setup}
\label{sec:experimental_setup}

\paragraph{Tasks and models.}
We use Qwen-Plus as the frozen task model and evaluate on HotpotQA~\citep{yang2018hotpotqa}, MuSiQue~\citep{trivedi2022musique}, and ProcessBench~\citep{zheng2025processbench}.
HotpotQA includes BM25~\citep{robertson2009probabilistic}, a dense selector, LongLLMLingua~\citep{jiang2024longllmlingua}, Selective Context~\citep{li2023compressing}, and RECOMP~\citep{xu2024recomp}; MuSiQue uses the latter four; and ProcessBench uses the dense selector, LongLLMLingua, and Selective Context.
Compressor--dataset pairings are chosen based on compatibility with each task's input structure and evaluation protocol.

All configurations use retention budgets $\mathcal{B}=\{0.25,0.50,0.75,1\}$, with 90 or 240 fit inputs and 180 inputs each for calibration and testing.
ProcessBench uses MATH for fitting and Olympiad for calibration and testing.
We set the utility-loss tolerance to $\epsilon=0.10$ and the certification error level to $\delta=0.01$.
We use $\alpha=0.10$ as a reference risk budget to study the compression--risk trade-off, and evaluate stricter budgets of 3\%, 5\%, and 7.5\% in RQ1.

\paragraph{Comparisons and ablations.}
We compare DiffContext with three uncalibrated fixed budgets and a certified fixed-budget baseline selected by the same certification procedure, testing budgets in decreasing retention order.
All policies use matched test inputs within each configuration.
To examine the contribution of independent certification, we also evaluate a fit-only selector sharing DiffContext's fitted predictor, cost estimator, and frozen adaptive candidate family.

\paragraph{Evaluation metrics.}
We report Token-Cost Saving (CTS) relative to full-context inference and observed test harm.
Let $N_i^\pi$ and $N_i^{\mathrm{full}}$ denote the task model's total input and output token counts for instance $i$ under policy $\pi$ and full context, respectively:
\begin{align}
\operatorname{CTS}(\pi)
&=\frac{1}{n}\sum_{i=1}^{n}
\left(1-\frac{N_i^\pi}{N_i^{\mathrm{full}}}\right),
\label{eq:cts}\\
\widehat H_\epsilon(\pi)
&=\frac{1}{n}\sum_{i=1}^{n}
h_\epsilon\bigl(x_i,\pi(q_i,C_i)\bigr).
\label{eq:test_harm}
\end{align}
Higher CTS and lower harm are preferred.
Task utility is answer token F1 for HotpotQA and MuSiQue, and error-localization correctness for ProcessBench.
To summarize the savings--harm trade-off, we additionally report a post hoc risk-priority score.
With CTS and harm expressed as fractions, define
\begin{align}
s_\alpha(\pi)
&=
\begin{cases}
1+\dfrac{\operatorname{CTS}(\pi)}
{1+\widehat H_\epsilon(\pi)/\alpha},
& \widehat H_\epsilon(\pi)\leq\alpha,\\[4pt]
\dfrac{\alpha}{\widehat H_\epsilon(\pi)},
& \widehat H_\epsilon(\pi)>\alpha,
\end{cases}
\label{eq:risk_priority_score}\\
T^{\mathrm{rel}}_\alpha(\pi)
&=\frac{s_\alpha(\pi)}{s_\alpha(\pi_{\mathrm{CF}})}.
\label{eq:relative_risk_score}
\end{align}
Here, $\pi_{\mathrm{CF}}$ is the certified fixed-budget policy for the same configuration.
The score rewards savings within the observed harm limit and penalizes exceedance.
Certified fixed is normalized to one, with higher scores indicating a more favorable trade-off under this criterion.
We average scores after configuration-level normalization.
Appendix~\ref{app:relative_score} provides calculation details; mean harm excess is defined in Table~\ref{tab:component_ablation}.

\subsection{RQ1: Compression under Different Risk Limits}
\label{sec:exp_risk_validity}

\begin{figure}[t]
\centering
\includegraphics[width=\linewidth]{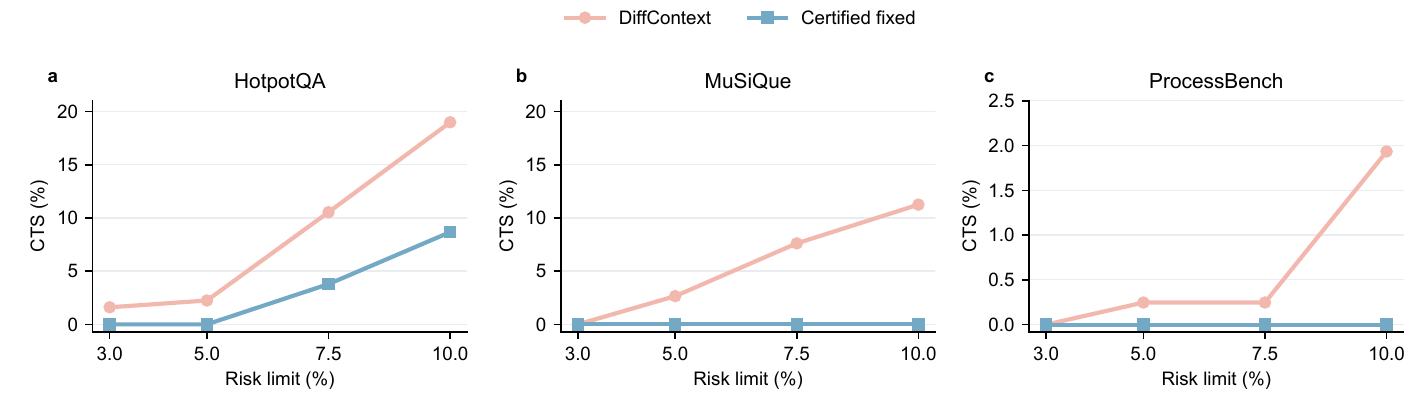}
\caption{Token savings under a common certification requirement. Panels report mean test CTS across compressors within each dataset at risk limits of 3\%, 5\%, 7.5\%, and 10\%; higher CTS indicates greater savings. DiffContext and certified fixed budgets use the same fixed-sequence calibration protocol ($\delta=0.01$), with fitted predictors and candidate families held fixed. Each configuration has 180 calibration and 180 test inputs. Markers identify evaluated settings; lines guide the eye.}
\label{fig:calibration_tradeoff}
\end{figure}

Figure~\ref{fig:calibration_tradeoff} examines compression savings under different risk limits while holding the fitted predictors and candidate sequences fixed.
Relaxing the limit allows additional cost-saving policies to pass certification, increasing mean CTS on both question-answering datasets.
ProcessBench retains smaller savings, showing that the compression available under a common risk requirement depends on the task--compressor combination.

At the reference risk limit, DiffContext retains nonzero compression in eleven of twelve configurations, with observed test harm below the limit throughout.
Independent certification therefore permits useful compression across most evaluated settings, while the risk budget determines how much compression can be retained.

\subsection{RQ2: Adaptive Selection versus Fixed Budgets}
\label{sec:exp_fixed_comparison}

\begin{table*}[t]
\centering
\scriptsize
\setlength{\tabcolsep}{3pt}
\renewcommand{\arraystretch}{1.08}
\caption{Fixed-budget and adaptive policies on 180 matched test inputs per configuration. CTS and observed Harm are percentages; higher CTS and lower Harm are preferred. The dimensionless descriptive score $T^{\mathrm{rel}}_{0.10}$ is normalized to certified fixed within each configuration (baseline 1; higher is preferred). Bold marks the highest score in each row, including ties; $\dagger$ marks test Harm above 10\%. Individual fixed-budget columns report test outcomes without certification; certified-policy selection uses independent calibration data. Certified fixed and DiffContext use $\alpha=0.10$, $\delta=0.01$; certified fixed selects 0.50 for HotpotQA--RECOMP and full context otherwise.}
\label{tab:fixed_vs_adaptive}
\begin{adjustbox}{max width=\linewidth}
\begin{tabular}{ll*{15}{r}}
\toprule
\multirow{2}{*}{Dataset} & \multirow{2}{*}{Compressor} & \multicolumn{3}{c}{Fixed 0.25} & \multicolumn{3}{c}{Fixed 0.50} & \multicolumn{3}{c}{Fixed 0.75} & \multicolumn{3}{c}{Certified fixed} & \multicolumn{3}{c}{DiffContext (certified)} \\
\cmidrule(lr){3-5}\cmidrule(lr){6-8}\cmidrule(lr){9-11}\cmidrule(lr){12-14}\cmidrule(lr){15-17}
& & CTS & Harm & $T^{\mathrm{rel}}_{0.10}$ & CTS & Harm & $T^{\mathrm{rel}}_{0.10}$ & CTS & Harm & $T^{\mathrm{rel}}_{0.10}$ & CTS & Harm & $T^{\mathrm{rel}}_{0.10}$ & CTS & Harm & $T^{\mathrm{rel}}_{0.10}$ \\
\midrule
\multirow{5}{*}{HotpotQA}
& BM25 & 74.23 & 21.11$^\dagger$ & 0.474 & 50.61 & 9.44 & \textbf{1.260} & 27.16 & 8.89 & 1.144 & 0.00 & 0.00 & 1.000 & 22.66 & 6.67 & 1.136 \\
& Dense & 74.13 & 22.22$^\dagger$ & 0.450 & 50.56 & 15.00$^\dagger$ & 0.667 & 27.78 & 6.67 & \textbf{1.167} & 0.00 & 0.00 & 1.000 & 14.47 & 5.56 & 1.093 \\
& LongLLMLingua & 83.02 & 46.67$^\dagger$ & 0.214 & 67.28 & 40.56$^\dagger$ & 0.247 & 38.14 & 25.56$^\dagger$ & 0.391 & 0.00 & 0.00 & 1.000 & 3.07 & 2.22 & \textbf{1.025} \\
& Selective Context & 68.13 & 32.78$^\dagger$ & 0.305 & 38.25 & 19.44$^\dagger$ & 0.514 & 16.41 & 5.00 & \textbf{1.109} & 0.00 & 0.00 & 1.000 & 14.88 & 6.67 & 1.089 \\
& RECOMP & 68.77 & 16.11$^\dagger$ & 0.510 & 43.33 & 10.00 & 1.000 & 18.91 & 3.89 & 0.934 & 43.33 & 10.00 & 1.000 & 39.81 & 7.78 & \textbf{1.006} \\
\midrule
\multirow{4}{*}{MuSiQue}
& Dense & 73.87 & 25.00$^\dagger$ & 0.400 & 50.03 & 15.56$^\dagger$ & 0.643 & 25.26 & 8.89 & \textbf{1.134} & 0.00 & 0.00 & 1.000 & 15.29 & 6.11 & 1.095 \\
& LongLLMLingua & 88.19 & 43.33$^\dagger$ & 0.231 & 74.51 & 40.56$^\dagger$ & 0.247 & 47.36 & 31.11$^\dagger$ & 0.321 & 0.00 & 0.00 & 1.000 & 6.00 & 1.11 & \textbf{1.054} \\
& Selective Context & 69.67 & 42.22$^\dagger$ & 0.237 & 40.03 & 29.44$^\dagger$ & 0.340 & 17.13 & 11.67$^\dagger$ & 0.857 & 0.00 & 0.00 & 1.000 & 8.11 & 6.67 & \textbf{1.049} \\
& RECOMP & 70.55 & 18.33$^\dagger$ & 0.546 & 44.52 & 10.56$^\dagger$ & 0.947 & 19.33 & 6.67 & 1.116 & 0.00 & 0.00 & 1.000 & 15.58 & 2.22 & \textbf{1.127} \\
\midrule
\multirow{3}{*}{ProcessBench}
& Dense & 54.13 & 36.67$^\dagger$ & 0.273 & 38.92 & 34.44$^\dagger$ & 0.290 & 21.46 & 26.67$^\dagger$ & 0.375 & 0.00 & 0.00 & 1.000 & 5.06 & 2.78 & \textbf{1.040} \\
& LongLLMLingua & 50.23 & 44.44$^\dagger$ & 0.225 & 40.50 & 43.33$^\dagger$ & 0.231 & 29.18 & 42.22$^\dagger$ & 0.237 & 0.00 & 0.00 & 1.000 & 0.74 & 0.00 & \textbf{1.007} \\
& Selective Context & 49.94 & 39.44$^\dagger$ & 0.254 & 29.37 & 35.56$^\dagger$ & 0.281 & 11.61 & 27.78$^\dagger$ & 0.360 & 0.00 & 0.00 & \textbf{1.000} & 0.00 & 0.00 & \textbf{1.000} \\
\midrule
\multicolumn{2}{l}{Mean across configurations} & 68.74 & 32.36 & 0.343 & 47.33 & 25.32 & 0.556 & 24.98 & 17.09 & 0.762 & 3.61 & 0.83 & 1.000 & 12.14 & 3.98 & \textbf{1.060} \\
\bottomrule
\end{tabular}
\end{adjustbox}
\end{table*}

Under the same independent certification requirement, DiffContext increases mean CTS from 3.61\% to 12.14\%, with higher savings in most configurations (Table~\ref{tab:fixed_vs_adaptive}).
Certified fixed returns full context in all but one configuration, whereas DiffContext retains positive savings in eleven.
This difference highlights the benefit of input-dependent allocation: adaptive policies can preserve more context where predicted harm is high and compress more aggressively elsewhere, instead of applying one retention budget to every input.
DiffContext also exceeds the certified-fixed reference on the relative score in most configurations.
The full-context fallback of certified fixed budgets indicates that none of the tested uniform compression budgets passed the certification procedure in those configurations; adaptive allocation nevertheless recovers savings under the same requirement.

Against uncalibrated fixed budgets, DiffContext achieves a higher risk-priority relative score in most settings, including eight of twelve configurations against Fixed 0.75.
Although this fixed budget yields greater mean token savings, its test harm exceeds the limit in half of the configurations, whereas DiffContext has no observed exceedances.
Consequently, DiffContext obtains a higher mean relative score, 1.060 versus 0.762.
The comparison shows how input-dependent selection preserves useful compression while reducing the harm associated with a uniform budget.

\subsection{RQ3: The Role of Independent Risk Certification}
\label{sec:exp_component_ablation}

\begin{table}[t]
\centering
\small
\setlength{\tabcolsep}{3pt}
\renewcommand{\arraystretch}{1.08}
\caption{Independent certification applied to the same frozen adaptive candidate family on 180 matched test inputs per configuration. CTS and observed Harm are percentages; $T^{\mathrm{rel}}_{0.10}$ is dimensionless and uses the same certified-fixed reference as Table~\ref{tab:fixed_vs_adaptive}. Higher CTS and scores and lower Harm are preferred. Bold marks the higher paired score; $\dagger$ marks observed test Harm above 10\%. Mean excess is $\max(\mathrm{Harm}-10,0)$ in percentage points, averaged over all twelve configurations.}
\label{tab:component_ablation}
\begin{adjustbox}{max width=\linewidth}
\begin{tabular}{ll*{6}{r}}
\toprule
\multirow{2}{*}{Dataset} & \multirow{2}{*}{Compressor} & \multicolumn{3}{c}{Fit-only (uncertified)} & \multicolumn{3}{c}{DiffContext (certified)} \\
\cmidrule(lr){3-5}\cmidrule(lr){6-8}
& & CTS & Harm & $T^{\mathrm{rel}}_{0.10}$ & CTS & Harm & $T^{\mathrm{rel}}_{0.10}$ \\
\midrule
\multirow{5}{*}{HotpotQA}
& BM25 & 38.19 & 8.89 & \textbf{1.202} & 22.66 & 6.67 & 1.136 \\
& Dense & 50.18 & 17.22$^\dagger$ & 0.581 & 14.47 & 5.56 & \textbf{1.093} \\
& LongLLMLingua & 19.78 & 15.00$^\dagger$ & 0.667 & 3.07 & 2.22 & \textbf{1.025} \\
& Selective Context & 35.70 & 18.89$^\dagger$ & 0.529 & 14.88 & 6.67 & \textbf{1.089} \\
& RECOMP & 42.95 & 8.33 & \textbf{1.015} & 39.81 & 7.78 & 1.006 \\
\midrule
\multirow{4}{*}{MuSiQue}
& Dense & 40.62 & 17.22$^\dagger$ & 0.581 & 15.29 & 6.11 & \textbf{1.095} \\
& LongLLMLingua & 36.11 & 16.11$^\dagger$ & 0.621 & 6.00 & 1.11 & \textbf{1.054} \\
& Selective Context & 27.92 & 16.67$^\dagger$ & 0.600 & 8.11 & 6.67 & \textbf{1.049} \\
& RECOMP & 42.16 & 11.11$^\dagger$ & 0.900 & 15.58 & 2.22 & \textbf{1.127} \\
\midrule
\multirow{3}{*}{ProcessBench}
& Dense & 24.46 & 16.11$^\dagger$ & 0.621 & 5.06 & 2.78 & \textbf{1.040} \\
& LongLLMLingua & 9.40 & 7.22 & \textbf{1.055} & 0.74 & 0.00 & 1.007 \\
& Selective Context & 20.18 & 15.56$^\dagger$ & 0.643 & 0.00 & 0.00 & \textbf{1.000} \\
\midrule
\multicolumn{2}{l}{Mean across configurations} & 32.30 & 14.03 & 0.751 & 12.14 & 3.98 & \textbf{1.060} \\
\bottomrule
\end{tabular}
\end{adjustbox}
\end{table}

Table~\ref{tab:component_ablation} compares two policy-selection procedures using the same fitted predictor, cost estimator, and frozen adaptive candidate family.
Fit-only selection uses fit-set outcomes, whereas DiffContext selects a policy through independent calibration.
DiffContext reduces mean test harm from 14.03\% to 3.98\%, while the number of configurations exceeding the observed harm limit
falls from nine to zero.
Mean harm excess likewise falls to zero.

This reduction comes with lower CTS, reflecting more conservative budget allocation.
Nevertheless, the mean relative score increases from 0.751 to 1.060, with DiffContext achieving a higher score in most configurations under the risk-priority criterion.
These results highlight the trade-off between compression savings and harm: while fit-only selection achieves greater savings, it more frequently exceeds the harm limit, whereas DiffContext retains compression benefits at lower observed harm.
Furthermore, Appendix~\ref{app:input_signal_followup} shows that restricted-feature controls achieve comparable savings under the same certification procedure, while the full predictor yields slightly lower mean observed harm.

\subsection{RQ4: Task-Model Expenditure and Amortization}
\label{sec:exp_deployment_cost}

\begin{figure}[t]
\centering
\includegraphics[width=\linewidth]{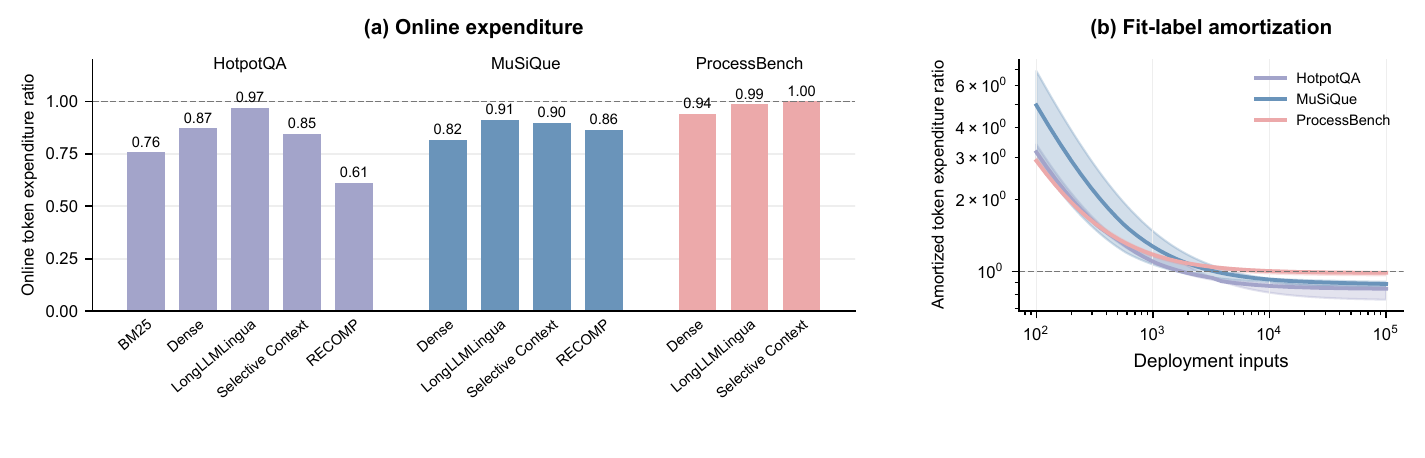}
\caption{Task-model expenditure relative to full context. (a) Online expenditure ratios. (b) Ratios after amortizing fit-label token expenditure over deployment inputs; lines and bands show medians and interquartile ranges across compressors within each dataset. Lower ratios are better, and values below the dashed parity line indicate savings. This partial cost accounting excludes compressor compute, calibration, predictor fitting, and controller execution.}
\label{fig:deployment_cost}
\end{figure}

The preceding experiments measure compression benefits through
token counts. Since input and output tokens have different prices,
we price them separately to assess task-model expenditure.
All eleven configurations with nonzero compression reduce online
expenditure to 0.61--0.99 times that of full-context inference
(Figure~\ref{fig:deployment_cost}a).
Generating fit labels introduces an upfront token expenditure,
which these online savings offset after approximately
640--14,000 deployment inputs
(Figure~\ref{fig:deployment_cost}b).
As deployment volume grows, the fit-label expenditure allocated
to each input decreases, and the amortized expenditure ratio
approaches the online ratio.
Thus, per-input savings determine the long-run expenditure reduction, while deployment scale determines when the initial fit-label expenditure is fully recovered through cumulative savings on task-model inference.
When independent calibration is included, the break-even volume increases from 640--14,000 to 1,917--49,922 deployment inputs (Appendix~\ref{app:deployment_cost}). Calibration evaluates every candidate policy on the 180 calibration inputs, so it can cost as much as generating the fit labels.

\section{Related Work}
\label{sec:related_work}

\paragraph{Context compression.}
Context compression reduces task-model input by selecting or summarizing content~\citep{li2025prompt}. Text-filtering methods decide what to retain~\citep{chung2024selection,jiang2023llmlingua,liskavets2025prompt,zhang2025long}: Selective Context uses self-information, LongLLMLingua uses question relevance, and LLMLingua-2 learns token-level retention~\citep{li2023compressing,jiang2024longllmlingua,pan2024llmlingua}. Summarization and task-oriented reformulation provide other ways to preserve useful information, including RECOMP's task-feedback-trained compressor~\citep{lee2024human,xu2024recomp,zhao2025dac,cheng2024xrag}. DiffContext leaves content selection to these compressors and instead controls the requested retention budget.

\paragraph{Adaptive resource allocation.}
Input-dependent methods also vary the amount of context or computation used~\citep{yue2025inference}. AdaComp predicts how many retrieved documents a query needs~\citep{zhang2024adacomp}; RouteLLM routes between models, while Conformal Thinking calibrates reasoning-time computation~\citep{ong2025routellm, wang2026conformal}. PoC predicts normalized task-performance retention relative to full context and selects the smallest retention ratio meeting a predicted performance floor for an existing compressor~\citep{zhao2026poc}. Instead, DiffContext learns harm scores from binary harm labels and constructs budget policies by minimizing predicted cost plus a weighted harm score. Independent calibration then selects a deployment policy from a policy family frozen before calibration, providing a finite-sample population-harm guarantee under the stated sampling assumptions. 

\paragraph{Statistical risk control.}
Conformal Risk Control calibrates predictive rules for bounded losses, with monotonicity required in its basic formulation~\citep{angelopoulos2024conformal}. Learn then Test instead constructs candidate rules before calibration and tests them against a risk requirement~\citep{angelopoulos2025learn}. DiffContext uses its fixed-sequence testing procedure to select among frozen budget policies; the resulting guarantee does not require their population risks to vary monotonically along
the prespecified policy testing sequence.

\section{Conclusion}
\label{sec:conclusion}

DiffContext uses offline task feedback to construct input-dependent budget policies for a frozen compressor and task model, then selects a deployment policy through independent calibration. Under i.i.d.\ calibration and deployment sampling, fixed-sequence testing provides a finite-sample population-harm guarantee for the selected policy. Across twelve configurations, DiffContext retains useful compression in most settings and improves token reduction over certified fixed budgets. These results show that risk control need not impose one retention budget on every input. In future work, we will incorporate measured compressor execution costs into the budget-selection objective and evaluate whether richer semantic features improve allocation enough to justify their additional inference cost.

\subsection*{AI use statement}

We have not used generative AI tools to generate synthetic data, develop theoretical models, formulate or prove mathematical claims, propose or refine hypotheses, design or implement the methodology, or interpret results; these tasks were performed by the authors, and the remaining tasks requiring disclosure are not applicable to this work. We used generative AI tools to edit the manuscript for readability, to brainstorm phrasing and structure, and to format references. All AI-assisted edits were reviewed and verified by the authors. We take responsibility for the final content of this work, including text, claims, and artifacts produced with the aid of generative AI.

\clearpage
\appendix
\onecolumn
\raggedbottom
\setcounter{figure}{0}
\renewcommand{\thefigure}{S\arabic{figure}}
\renewcommand{\theHfigure}{supp.\arabic{figure}}
\setcounter{table}{0}
\renewcommand{\thetable}{S\arabic{table}}
\renewcommand{\theHtable}{supp.\arabic{table}}

\section{Experimental Configuration}
\label{app:experimental_details}
Table~\ref{tab:experimental_matrix} provides the configuration-level split sizes and retention budgets used in the experiments. It complements the dataset and model descriptions in the main text.
\begin{table}[h]
\centering
\scriptsize
\setlength{\tabcolsep}{3pt}
\caption{Experimental configurations with the unified retention grid. The task model is Qwen-Plus. ProcessBench fitting uses MATH and calibration/testing use Olympiad.}
\label{tab:experimental_matrix}
\begin{adjustbox}{max width=\linewidth}
\begin{tabular}{cccccc}
\toprule
Dataset & Compressor & $n_{fit}$ & $n_{cal}$ & $n_{test}$ & Budgets \\
\midrule
\multirow{5}{*}{HotpotQA} & BM25 & 240 & 180 & 180 & 0.25, 0.50, 0.75, 1.00 \\
 & Dense & 90 & 180 & 180 & 0.25, 0.50, 0.75, 1.00 \\
 & LongLLMLingua & 90 & 180 & 180 & 0.25, 0.50, 0.75, 1.00 \\
 & Selective Context & 90 & 180 & 180 & 0.25, 0.50, 0.75, 1.00 \\
 & RECOMP & 90 & 180 & 180 & 0.25, 0.50, 0.75, 1.00 \\
\multirow{4}{*}{MuSiQue} & Dense & 90 & 180 & 180 & 0.25, 0.50, 0.75, 1.00 \\
 & LongLLMLingua & 90 & 180 & 180 & 0.25, 0.50, 0.75, 1.00 \\
 & Selective Context & 240 & 180 & 180 & 0.25, 0.50, 0.75, 1.00 \\
 & RECOMP & 240 & 180 & 180 & 0.25, 0.50, 0.75, 1.00 \\
\multirow{3}{*}{ProcessBench} & Dense & 90 & 180 & 180 & 0.25, 0.50, 0.75, 1.00 \\
 & LongLLMLingua & 90 & 180 & 180 & 0.25, 0.50, 0.75, 1.00 \\
 & Selective Context & 90 & 180 & 180 & 0.25, 0.50, 0.75, 1.00 \\
\bottomrule
\end{tabular}
\end{adjustbox}
\end{table}

\section{Predictors and Policy Construction}
\label{app:implementation}
\subsection{Input Features}
The controller uses eight input statistics: context-token count, number of context units, query-token count, mean and standard deviation of unit-token counts, and mean, maximum, and standard deviation of query--unit lexical overlap. Lexical terms are lowercased alphanumeric strings. For query-term set $Q$ and unit-term set $T_j$, overlap is $|Q\cap T_j|/\max(1,|Q|)$. Empty collections receive zero summary statistics.

For each compressed action, the predictor additionally receives $b$, $bL_C$, and $(L_q+bL_C)/(L_q+L_C)$, where $L_C$ is the sum of context-unit token counts and $L_q$ is the query-token count. These feature lengths support pre-compression scoring; realized context reduction is measured from the resulting context. This gives eleven features per input--budget pair. Context length is lower-bounded by one in the length ratios. Full context is excluded from classifier fitting and assigned predicted harm zero. These pre-compression statistics provide inexpensive decision signals without an additional semantic encoder. Richer semantic representations remain a direction for future work, where improvements in budget allocation must be weighed against their inference cost.

\subsection{Harm Predictor}
Three base classifiers are considered: standardized logistic regression ($C=1$, balanced class weights, 3,000 maximum iterations), a random forest (500 trees, maximum depth 5, minimum leaf size 5, balanced-subsample class weights), and extra trees (500 trees, maximum depth 6, minimum leaf size 5, balanced class weights). Each is combined with either a global or a budget-specific Platt map.

Five shuffled folds are formed at the example level, keeping all budget observations for an example in the same fold. The resulting out-of-fold probabilities supply the inputs to the Platt fit. Probabilities are clipped to $[10^{-6},1-10^{-6}]$ before taking logits. The Platt map is logistic regression on these logits with $C=10^6$ and a maximum of 2,000 iterations; a single-class target uses its empirical prevalence. The post-Platt fit diagnostics reuse the labels that estimate this map; they measure fit-stage behavior.

For each classifier--Platt-map combination, candidate policies are evaluated on fit data using calibrated out-of-fold scores. For this model-selection step, a candidate is admissible when its measured fit harm is at most 0.05. Model selection first minimizes the measured fit cost of an admissible candidate, then Brier score, then negative area under the precision--recall curve. The selected base classifier is refitted on all fit examples, retaining the Platt map learned from out-of-fold scores. The out-of-fold matrix is used for fit-stage model selection and candidate construction; the refitted classifier supplies the scores of the final candidate functions used on calibration and deployment inputs. The policy risk certificate comes from the independent calibration set, not from Platt scaling. Table~\ref{tab:selected_predictors} reports the classifier and Platt mapping selected for each configuration using fit data only.

\begin{table}[t]
\centering
\small
\setlength{\tabcolsep}{4pt}
\caption{Selected harm predictors for the main experiments. Classifier and Platt-map selection uses only fit data. Budget-specific denotes a separate Platt mapping for each compressed budget.}
\label{tab:selected_predictors}
\begin{adjustbox}{max width=\linewidth}
\begin{tabular}{llll}
\toprule
Dataset & Compressor & Classifier & Platt mapping \\
\midrule
HotpotQA & BM25 & Extra Trees & Budget-specific \\
HotpotQA & Dense & Extra Trees & Budget-specific \\
HotpotQA & LongLLMLingua & Extra Trees & Budget-specific \\
HotpotQA & Selective Context & Logistic regression & Budget-specific \\
HotpotQA & RECOMP & Random forest & Budget-specific \\
MuSiQue & Dense & Random forest & Global \\
MuSiQue & LongLLMLingua & Extra Trees & Budget-specific \\
MuSiQue & Selective Context & Random forest & Budget-specific \\
MuSiQue & RECOMP & Random forest & Budget-specific \\
ProcessBench & Dense & Random forest & Global \\
ProcessBench & LongLLMLingua & Extra Trees & Global \\
ProcessBench & Selective Context & Extra Trees & Budget-specific \\
\bottomrule
\end{tabular}
\end{adjustbox}
\end{table}

\subsection{Fit Supervision and Label Alignment}
\label{app:label_diagnostics}
The harm predictor is trained on the stored binary \texttt{induced\_error} labels, denoted $\widetilde h_i(b)$. In six question-answering configurations, these labels were generated from drops in binary answer correctness rather than the answer-F1 utility used by the formal harm event in Eq.~\ref{eq:compression_harm}. Consequently, 5--30 of the 270 compressed fit records per configuration disagree with the formal event (Table~\ref{tab:label_diagnostics}). These stored labels serve only as fit-stage proxy supervision; independent calibration and test evaluation use the formal harm event defined in the main text.

A nested comparison confined to the fit split examines the effect of replacing those labels. Three outer folds reserve 30 of the 90 inputs for evaluation in each fold, while five inner folds support classifier selection and Platt scaling on the remaining 60. Stored-label and F1-drop-label variants share folds, seeds, and model-selection settings. Both rich and length-only feature sets are refitted within this comparison. The mean per-budget AUROC of the rich predictor, computed from pooled outer-fold predictions, does not improve in any of the six configurations. These fits characterize label alignment; the reported deployment policies retain their stored-label supervision. The mean per-budget AUROC values of 0.392--0.538 indicate weak discrimination among inputs at a fixed budget in these nested fits; the policy-level effect of the prediction signals is evaluated separately through the feature controls in Appendix~\ref{app:input_signal_followup}.

\begin{table}[htbp]
\centering\small
\caption{Stored fit-label disagreement and a nested comparison confined to the fit split. The last two columns report mean per-budget AUROC for rich features, using pooled outer-fold predictions against the F1-drop target. Each affected configuration has 90 fit inputs and 270 compressed input--budget records.}
\label{tab:label_diagnostics}
\begin{tabular}{ccccc}
\toprule
Dataset & Compressor & Disagreeing labels & Stored labels & F1-drop labels \\
\midrule
\multirow{4}{*}{HotpotQA} & Dense & 8/270 & 0.461 & 0.450 \\
 & LongLLMLingua & 20/270 & 0.475 & 0.453 \\
 & Selective Context & 7/270 & 0.465 & 0.371 \\
 & RECOMP & 5/270 & 0.392 & 0.386 \\
\multirow{2}{*}{MuSiQue} & Dense & 15/270 & 0.538 & 0.526 \\
 & LongLLMLingua & 30/270 & 0.459 & 0.424 \\
\bottomrule\end{tabular}\end{table}

\subsection{Token-Cost Estimate}
The cost branch combines a length proxy with an action-specific residual correction. For fit example $i$, let $c_i(b)$ be its recorded normalized token cost and define
\begin{equation}
 a(z_i,b)=\frac{L_{q,i}+bL_{C,i}}{L_{q,i}+L_{C,i}},\qquad
 d_b=\operatorname{median}_{i\in\mathcal D_{\rm fit}}[c_i(b)-a(z_i,b)].
\end{equation}
Writing $z=(q,C)$ for the online input, the raw estimate is $\widetilde c(z,b)=a(z,b)+d_b$. If $c_{\min}$ and $c_{\max}$ are its extrema over fit input--action pairs, the score used by the controller is
\begin{equation}
 \widehat c(z,b)=\operatorname{clip}\left(
 \frac{\widetilde c(z,b)-c_{\min}}{\max(c_{\max}-c_{\min},10^{-12})},0,1.5\right).
\end{equation}
The residuals and normalization constants are frozen after fitting. This branch uses lengths and cost feedback independently of the harm predictor. Because scaling can change the numerical value of the full-context score, $\widehat c(z,1)$ need not equal the realized normalized cost $c_{\mathrm{tok}}(x,1)=1$; the former is a decision score and the latter is used to measure actual savings.

\subsection{Finite Policy Family}
\label{app:fit_policy}
To instantiate the cost--risk policy family in the main text, we search the action-switching points induced by the fit data. Ties in action scores follow the stored action order, and the full-context policy is maintained separately as a fallback.

For a fit input $z$ and actions $b,b^\prime$ with unequal predicted risks, their score-intersection multiplier is
\begin{equation}
 \lambda_{z,b,b^\prime}=\frac{\widehat c(z,b^\prime)-\widehat c(z,b)}{\widehat r_\theta(\phi(z),b)-\widehat r_\theta(\phi(z),b^\prime)}.
\end{equation}
The search retains positive, finite intersections across fit examples. It rounds these values to twelve decimal places and removes duplicates. Representatives include zero, a point below the first intersection, midpoints between successive intersections, and a point above the last intersection. If no positive intersection exists, the search uses zero.

Policies with identical fit-set action vectors are deduplicated. Final candidate construction uses a fit-harm cap of 1.0 and retains policies improving measured fit cost over full context; this cap does not exclude any binary-harm policy on its own. It selects representatives across a grid of fit compression coverage values and empirical coverage quantiles. For a target coverage, ties are resolved by distance to that target, lower fit harm, and then higher fit cost. The resulting candidates are ordered by decreasing fit cost, then increasing fit harm and coverage. If the candidate limit is exceeded, evenly spaced positions in this order are retained. The limit is twelve candidates. This weight sequence is constructed without calibration outcomes. The refitted classifier, retained Platt map, cost estimator, candidate weights, and action tie-breaking then define the final functions evaluated on calibration inputs and later used for deployment; no candidate is revised after inspecting calibration harm.

\paragraph{Fit-only policy selection.}
The fit-only selector uses the same fitted predictor, cost estimator,
and frozen adaptive candidate family as DiffContext.
It chooses the candidate with the lowest measured fit cost among
those with measured fit harm at most 0.10.

\section{Calibration Algorithm and Guarantee}
\label{app:calibration_proof}
For frozen policy $\pi_j$, let $m_j$ be the number of harm events among $n$ calibration examples. Its one-sided binomial upper bound is
\begin{equation}
 U_\delta(m_j,n)=
 \begin{cases}
 \operatorname{Beta}^{-1}(1-\delta;m_j+1,n-m_j),&m_j<n,\\
 1,&m_j=n.
 \end{cases}
\end{equation}
The policy passes when $U_\delta(m_j,n)\leq\alpha$. Testing proceeds through the frozen order and stops at the first failure.

The policy outcomes can be computed from cached input--budget evaluations, so certification does not require repeating task-model calls for actions already evaluated. The following proposition establishes the guarantee for the stopping rule in the main text.

\paragraph{Proposition.}
Condition on the fit data and all choices used to construct the policy sequence. Suppose calibration examples are independent draws from the deployment distribution and each frozen policy defines a pointwise Bernoulli harm event. Then the returned policy satisfies
\begin{equation}
 \Pr_{D_{\rm cal}}\{R_\epsilon(\hat\pi)>\alpha\}\leq\delta,
 \qquad R_\epsilon(\pi)=\mathbb E[h_\epsilon(X,\pi(Q,C))].
\end{equation}

\paragraph{Proof.}
If every candidate has risk at most $\alpha$, the claim follows immediately, since full context also has zero risk. Otherwise, let $j_0$ be the first candidate in the fixed order with $R_\epsilon(\pi_{j_0})>\alpha$. Returning any unsafe candidate requires passing candidate $j_0$: a failure there stops the procedure before any later candidate can be returned. Thus
\begin{align}
 \Pr\{R_\epsilon(\hat\pi)>\alpha\}
 &\leq \Pr\{U_\delta(m_{j_0},n)\leq\alpha\}\\
 &\leq \Pr\{U_\delta(m_{j_0},n)<R_\epsilon(\pi_{j_0})\}\leq\delta,
\end{align}
where the final inequality is the coverage property of the one-sided binomial bound. The argument does not require independence between candidate tests or monotonicity of their true risks. Averaging over the fit data gives the unconditional statement. $\square$

This is a fixed-sequence testing guarantee: with probability at least $1-\delta$ over the calibration sample, the returned policy has population harm at most $\alpha$. It does not assert that the selected policy minimizes population cost over all possible policies. The confidence level applies separately to each certified method--configuration pair. For stochastic task execution, the harm event includes the execution randomness under the evaluation protocol. The distribution and execution protocol in this statement are those used for calibration.

\section{Evaluation Metrics and Paired Comparisons}
\label{app:complete_comparison}
\subsection{Token Savings, Harm, and Coverage}
In addition to CTS and test harm reported in the main text, the complete results include context-token reduction and compression coverage:
\begin{equation}
\operatorname{TRed}(\pi)=\frac1n\sum_{i=1}^n
\left[1-\frac{L(C_{b_i})}{L(C_i)}\right],
\qquad
\operatorname{Cov}(\pi)=\frac1n\sum_{i=1}^n\mathbf 1\{b_i<1\},
\end{equation}
where $b_i=\pi(q_i,C_i)$. Coverage counts a selected compression action even if its realized reduction is small.

\subsection{Relative Score and Aggregation}
\label{app:relative_score}
Equations~\ref{eq:risk_priority_score} and~\ref{eq:relative_risk_score} define a post hoc descriptive score with a risk-priority preference: for the nonnegative CTS values in these comparisons, observed harm above $\alpha$ gives $0<s_\alpha<1$, whereas positive savings within the limit give $s_\alpha>1$. Within the latter region, larger CTS increases the score and larger harm decreases it. The piecewise rule has a downward jump at $\alpha$ when CTS is positive; it explicitly prioritizes meeting the observed harm limit over retaining savings above that limit.

The relative score divides by the certified fixed-budget policy's score separately in each configuration. This reference selects full context in eleven configurations, for which $s_\alpha=1$. On HotpotQA--RECOMP it selects budget 0.50: $s_{0.10}=1+0.4333/(1+0.1000/0.10)=1.21665$. DiffContext has $s_{0.10}=1+0.3981/(1+0.0778/0.10)\approx1.223903$, giving $T^{\mathrm{rel}}_{0.10}\approx1.005962$, displayed as 1.006.

A relative score below one means a lower score than the reference, not necessarily a risk-limit exceedance. For example, Fixed 0.75 on HotpotQA--RECOMP has 3.89\% observed harm but a relative score of 0.934. Conversely, an uncertified policy can score above one if its test outcomes meet the threshold. Certification depends on the independent calibration bound, not the test-based score.

CTS and harm are expressed as fractions in the formulas and percentages in the tables; the relative score is dimensionless. Each input receives equal weight within its configuration. We compute the nonlinear score and reference normalization separately for each configuration, then average all twelve scores with equal weights. The recalculation uses the displayed two-decimal CTS and Harm; final relative scores are rounded to three decimal places. A mean relative score of 1.060 is a score ratio, not a 6\% token-cost reduction. The raw CTS and Harm remain available in the main tables.

\subsection{Paired Bootstrap}
For each configuration, both policies are evaluated on the same 180 test inputs. Each of 10,000 bootstrap replicates samples 180 matched input IDs with replacement. For CTS, harm, and task score, the replicate difference is the mean of the paired per-input differences. The auxiliary bootstrap score is $T^{\mathrm{soft}}_\alpha(\pi)=\operatorname{CTS}(\pi)/(1+\widehat H_\epsilon(\pi)/\alpha)$; it is a continuous discount and can remain positive above the risk limit. CTS and harm are recomputed within each resample before evaluating this auxiliary score. The 2.5th and 97.5th percentiles give the reported intervals, using seed 20260921. Intervals condition on the fitted and selected policies and are computed separately for each comparison without multiplicity correction. The relative-score recalculation is descriptive; no bootstrap intervals or significance claims for $T^{\mathrm{rel}}_{0.10}$ are reported, and the auxiliary intervals cannot be transferred to it.

\begin{figure}[t]
\centering
\includegraphics[width=\linewidth]{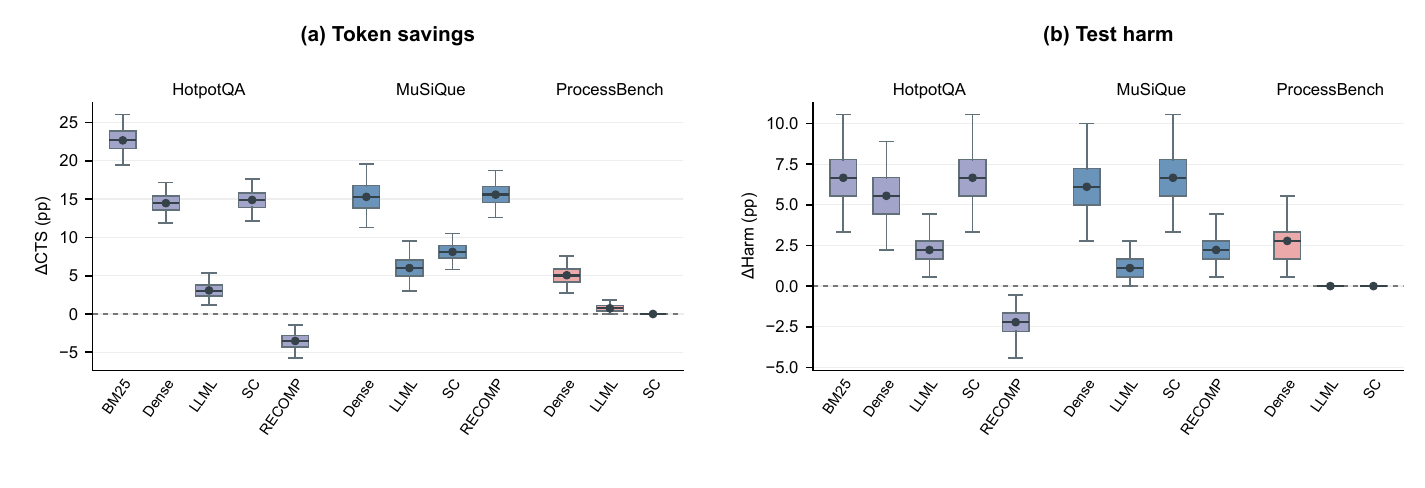}
\caption{Paired bootstrap distributions of DiffContext minus certified fixed budgets: (a) CTS and (b) test harm, in percentage points. Positive CTS differences indicate more savings; negative harm differences indicate less observed harm. Boxes show interquartile ranges, lines indicate medians, dots mark observed mean differences, and whiskers span percentile 95\% intervals from 10,000 paired resamples of 180 test inputs per configuration. These intervals describe CTS and harm, not the relative score. LLML: LongLLMLingua; SC: Selective Context.}
\label{fig:paired_cts_harm}
\end{figure}

Figure~\ref{fig:paired_cts_harm} shows the bootstrap distributions of CTS and harm differences against certified fixed budgets. The box spans the interquartile range, the internal line marks the median, the dot marks the observed mean difference, and the whiskers span the percentile 95\% interval. Table~\ref{tab:paired_bootstrap} reports the corresponding $T^{\mathrm{soft}}_{0.10}$ comparisons, and Table~\ref{tab:quality_intervals} reports task-score differences.

\begin{table}[t]
\centering
\footnotesize
\setlength{\tabcolsep}{15pt}
\caption{Paired differences in the auxiliary soft score $T^{\mathrm{soft}}_{0.10}$: DiffContext minus each baseline, in percentage points. Intervals are percentile 95\% intervals from 10,000 matched-input bootstrap resamples; the soft score is recomputed in every resample. These intervals do not apply to the relative score $T^{\mathrm{rel}}_{0.10}$.}
\label{tab:paired_bootstrap}
\begin{adjustbox}{max width=\linewidth}
\begin{tabular}{ccccc}
\toprule
Dataset & Compressor & Baseline & $\Delta T^{\mathrm{soft}}$ & 95\% CI \\
\midrule
\multirow{15}{*}{HotpotQA} & BM25 & Fixed & 13.60 & [10.79, 17.34] \\
 & BM25 & Budget-only & 1.11 & [-1.82, 4.19] \\
 & BM25 & Length-only & 2.46 & [0.07, 5.16] \\
 & Dense & Fixed & 9.30 & [7.49, 11.69] \\
 & Dense & Budget-only & 3.55 & [0.73, 6.61] \\
 & Dense & Length-only & -3.24 & [-6.13, -0.70] \\
 & LongLLMLingua & Fixed & 2.51 & [1.06, 3.94] \\
 & LongLLMLingua & Budget-only & 0.75 & [-1.41, 2.84] \\
 & LongLLMLingua & Length-only & -2.97 & [-5.07, -0.92] \\
 & Selective Context & Fixed & 8.93 & [7.10, 11.29] \\
 & Selective Context & Budget-only & 1.31 & [-1.55, 4.19] \\
 & Selective Context & Length-only & -1.20 & [-4.10, 1.55] \\
 & RECOMP & Fixed & 0.73 & [-1.57, 3.46] \\
 & RECOMP & Budget-only & 0.73 & [-1.57, 3.46] \\
 & RECOMP & Length-only & -0.92 & [-4.44, 2.43] \\
\multirow{12}{*}{MuSiQue} & Dense & Fixed & 9.49 & [7.35, 12.16] \\
 & Dense & Budget-only & 3.60 & [0.66, 6.75] \\
 & Dense & Length-only & 0.78 & [-1.62, 3.07] \\
 & LongLLMLingua & Fixed & 5.40 & [2.83, 8.19] \\
 & LongLLMLingua & Budget-only & 2.31 & [-0.80, 5.80] \\
 & LongLLMLingua & Length-only & -1.58 & [-3.25, -0.27] \\
 & Selective Context & Fixed & 4.87 & [3.68, 6.32] \\
 & Selective Context & Budget-only & 1.57 & [-0.12, 3.41] \\
 & Selective Context & Length-only & 3.40 & [1.99, 4.99] \\
 & RECOMP & Fixed & 12.75 & [9.97, 16.02] \\
 & RECOMP & Budget-only & -3.89 & [-7.84, -0.39] \\
 & RECOMP & Length-only & 4.54 & [1.57, 7.76] \\
\multirow{9}{*}{ProcessBench} & Dense & Fixed & 3.96 & [2.37, 5.65] \\
 & Dense & Budget-only & -2.05 & [-4.34, 0.15] \\
 & Dense & Length-only & -1.07 & [-2.94, 0.70] \\
 & LongLLMLingua & Fixed & 0.74 & [0.00, 1.85] \\
 & LongLLMLingua & Budget-only & -0.84 & [-2.29, 0.48] \\
 & LongLLMLingua & Length-only & -4.65 & [-6.25, -3.20] \\
 & Selective Context & Fixed & 0.00 & [0.00, 0.00] \\
 & Selective Context & Budget-only & -5.24 & [-6.94, -3.78] \\
 & Selective Context & Length-only & -6.25 & [-8.25, -4.47] \\
\bottomrule
\end{tabular}
\end{adjustbox}
\end{table}

\begin{table}[t]
\centering
\footnotesize
\setlength{\tabcolsep}{15pt}
\caption{Paired task-score differences: DiffContext minus each baseline (percentage points), with percentile 95\% intervals from 10,000 matched-input bootstrap resamples.}
\label{tab:quality_intervals}
\begin{adjustbox}{max width=\linewidth}
\begin{tabular}{ccccc}
\toprule
Dataset & Compressor & Baseline & Difference & 95\% CI \\
\midrule
\multirow{15}{*}{HotpotQA} & BM25 & Fixed & -4.58 & [-8.14, -1.45] \\
 & BM25 & Budget-only & 0.13 & [-3.33, 3.41] \\
 & BM25 & Length-only & -0.52 & [-2.59, 1.37] \\
 & Dense & Fixed & -4.20 & [-7.47, -1.23] \\
 & Dense & Budget-only & -2.63 & [-6.00, 0.70] \\
 & Dense & Length-only & -3.19 & [-6.38, -0.37] \\
 & LongLLMLingua & Fixed & -1.20 & [-2.78, -0.19] \\
 & LongLLMLingua & Budget-only & -0.28 & [-2.22, 1.67] \\
 & LongLLMLingua & Length-only & 3.72 & [0.72, 6.77] \\
 & Selective Context & Fixed & -2.16 & [-4.84, 0.49] \\
 & Selective Context & Budget-only & 0.76 & [-3.35, 4.77] \\
 & Selective Context & Length-only & -0.56 & [-3.88, 2.78] \\
 & RECOMP & Fixed & 1.81 & [0.14, 3.89] \\
 & RECOMP & Budget-only & 1.81 & [0.14, 3.89] \\
 & RECOMP & Length-only & -0.02 & [-1.79, 1.78] \\
\multirow{12}{*}{MuSiQue} & Dense & Fixed & -4.06 & [-7.03, -1.57] \\
 & Dense & Budget-only & -2.34 & [-5.44, 0.57] \\
 & Dense & Length-only & -1.48 & [-5.02, 1.98] \\
 & LongLLMLingua & Fixed & -0.63 & [-1.70, 0.00] \\
 & LongLLMLingua & Budget-only & 1.54 & [-0.52, 3.97] \\
 & LongLLMLingua & Length-only & 0.86 & [0.00, 2.27] \\
 & Selective Context & Fixed & -3.89 & [-7.02, -1.17] \\
 & Selective Context & Budget-only & -4.00 & [-7.45, -0.92] \\
 & Selective Context & Length-only & -3.70 & [-6.84, -0.94] \\
 & RECOMP & Fixed & -0.65 & [-3.01, 1.66] \\
 & RECOMP & Budget-only & -0.17 & [-3.56, 3.19] \\
 & RECOMP & Length-only & -3.40 & [-6.38, -0.68] \\
\multirow{9}{*}{ProcessBench} & Dense & Fixed & -1.67 & [-4.44, 1.11] \\
 & Dense & Budget-only & 1.11 & [-3.33, 5.56] \\
 & Dense & Length-only & -1.11 & [-5.00, 2.78] \\
 & LongLLMLingua & Fixed & 0.00 & [0.00, 0.00] \\
 & LongLLMLingua & Budget-only & 0.00 & [0.00, 0.00] \\
 & LongLLMLingua & Length-only & 4.44 & [0.56, 8.89] \\
 & Selective Context & Fixed & 0.00 & [0.00, 0.00] \\
 & Selective Context & Budget-only & 5.00 & [2.22, 8.33] \\
 & Selective Context & Length-only & 3.33 & [-0.56, 7.22] \\
\bottomrule
\end{tabular}
\end{adjustbox}
\end{table}

\subsection{Repeated fitting and calibration}
\label{app:repeated_fitting}

For each of the twelve configurations, we perform 30 repeated partitions of the original fit and calibration pool, preserving the original fit size of 90 or 240 and the calibration size of 180. The original 180-input test set remains fixed. Each repetition refits the cost estimator, repeats classifier and Platt-map selection, reconstructs the candidate policies, and performs independent certification. All four methods share the same partition. The seeds are fixed in advance, and all repetitions are retained.

Table~\ref{tab:repeated_fitting} summarizes the results after averaging the twelve configurations within each repetition. DiffContext exceeds the original certified fixed baseline in mean CTS in all 30 repetitions. The mean paired difference is 8.65 percentage points, with empirical 5th--95th percentiles of 5.15--12.12 percentage points. Configuration-level variation remains substantial.

\begin{table}[t]
\centering
\small
\setlength{\tabcolsep}{4pt}
\caption{Repeated fitting and calibration. CTS means, standard deviations, and empirical percentiles are computed over 30 repetitions after averaging twelve configurations within each repetition. All-full counts configuration-level runs in which every test input uses full context, including certified policies that make no compression decisions on the test set.}
\label{tab:repeated_fitting}
\begin{adjustbox}{max width=\linewidth}
\begin{tabular}{lrrrr}
\toprule
Method & \shortstack{CTS mean $\pm$ SD\\(\%)} & \shortstack{CTS 5--95\%\\(\%)} & \shortstack{Harm\\(\%)} & \shortstack{All-full\\/ 360} \\
\midrule
DiffContext & $11.18\pm1.46$ & 8.88--13.59 & 4.11 & 16 \\
Certified fixed & $2.53\pm2.22$ & 0.00--6.08 & 0.71 & 323 \\
Budget-only & $12.20\pm1.19$ & 10.53--13.86 & 4.17 & 8 \\
Length-only & $10.15\pm1.62$ & 8.06--12.81 & 3.75 & 35 \\
\bottomrule
\end{tabular}
\end{adjustbox}
\end{table}

The threshold at eight versus nine calibration harm events applies to both fixed and adaptive policies. Across the 360 configuration-level runs, certified fixed and DiffContext use full context for every test input in 323 and 16 runs, respectively. For HotpotQA--Dense, Fixed 0.75 incurs 13--22 calibration harm events and fails in all 30 repetitions.

These are retrospective partitions of a finite cached pool, with shared observations and task-model outputs across repetitions. The empirical percentiles describe partition sensitivity rather than confidence intervals. Pooling also changes the original source allocation where fitting and calibration used different subsets, including MATH and Olympiad for ProcessBench.

\section{Complete Policy Results and Feature Controls}
\label{app:input_signal_followup}
\subsection{Complete Test Results}
Tables~\ref{tab:complete_policy_comparison}--\ref{tab:complete_policy_processbench} give CTS, test harm, $T^{\mathrm{rel}}_{0.10}$, context-token reduction, coverage, and task score for DiffContext and the three certified comparison pipelines. All use the same 180 test inputs within a configuration. Table~\ref{tab:failure_summary} additionally reports DiffContext harm counts and inputs for which both DiffContext and certified fixed choose full context. In ProcessBench--Selective Context, the selected DiffContext policy assigns full context to every test input; this describes its decisions rather than a failure of every candidate's calibration test.
\begin{table}[t]
\centering
\footnotesize
\setlength{\tabcolsep}{3pt}
\caption{Complete certified-policy results on HotpotQA. CTS, Harm, TRed, Coverage, and task Score are percentages. The dimensionless $T^{\mathrm{rel}}_{0.10}$ uses the configuration's certified fixed-budget policy as reference (1).}
\label{tab:complete_policy_comparison}
\begin{adjustbox}{max width=\linewidth}
\begin{tabular}{cccccccc}
\toprule
Compressor & Policy & CTS & Harm & $T^{\mathrm{rel}}_{0.10}$ & TRed & Coverage & Score \\
\midrule
BM25 & DiffContext & 22.66 & 6.67 & 1.136 & 23.58 & 55.00 & 73.20 \\
BM25 & Fixed & 0.00 & 0.00 & 1.000 & 0.00 & 0.00 & 77.78 \\
BM25 & Budget-only & 21.51 & 7.22 & 1.125 & 22.33 & 78.89 & 73.07 \\
BM25 & Length-only & 17.95 & 6.11 & 1.111 & 18.64 & 48.89 & 73.72 \\
Dense & DiffContext & 14.47 & 5.56 & 1.093 & 15.15 & 42.22 & 73.58 \\
Dense & Fixed & 0.00 & 0.00 & 1.000 & 0.00 & 0.00 & 77.78 \\
Dense & Budget-only & 7.35 & 2.78 & 1.058 & 7.58 & 14.44 & 76.21 \\
Dense & Length-only & 18.12 & 4.44 & 1.125 & 19.06 & 54.44 & 76.78 \\
LongLLMLingua & DiffContext & 3.07 & 2.22 & 1.025 & 3.16 & 4.44 & 76.58 \\
LongLLMLingua & Fixed & 0.00 & 0.00 & 1.000 & 0.00 & 0.00 & 77.78 \\
LongLLMLingua & Budget-only & 1.95 & 1.11 & 1.018 & 2.00 & 2.22 & 76.86 \\
LongLLMLingua & Length-only & 9.74 & 7.78 & 1.055 & 10.07 & 14.44 & 72.86 \\
Selective Context & DiffContext & 14.88 & 6.67 & 1.089 & 15.87 & 38.89 & 75.62 \\
Selective Context & Fixed & 0.00 & 0.00 & 1.000 & 0.00 & 0.00 & 77.78 \\
Selective Context & Budget-only & 12.71 & 6.67 & 1.076 & 13.38 & 32.78 & 74.86 \\
Selective Context & Length-only & 15.76 & 5.56 & 1.101 & 16.81 & 73.89 & 76.17 \\
RECOMP & DiffContext & 39.81 & 7.78 & 1.006 & 41.37 & 89.44 & 74.04 \\
RECOMP & Fixed & 43.33 & 10.00 & 1.000 & 45.00 & 100.00 & 72.23 \\
RECOMP & Budget-only & 43.33 & 10.00 & 1.000 & 45.00 & 100.00 & 72.23 \\
RECOMP & Length-only & 38.86 & 6.67 & 1.014 & 40.33 & 85.56 & 74.06 \\
\bottomrule
\end{tabular}
\end{adjustbox}
\end{table}

\begin{table}[t]
\centering
\footnotesize
\setlength{\tabcolsep}{3pt}
\caption{Complete certified-policy results on MuSiQue. CTS, Harm, TRed, Coverage, and task Score are percentages. The dimensionless $T^{\mathrm{rel}}_{0.10}$ uses the configuration's certified fixed-budget policy as reference (1).}
\label{tab:complete_policy_musique}
\begin{adjustbox}{max width=\linewidth}
\begin{tabular}{cccccccc}
\toprule
Compressor & Policy & CTS & Harm & $T^{\mathrm{rel}}_{0.10}$ & TRed & Coverage & Score \\
\midrule
Dense & DiffContext & 15.29 & 6.11 & 1.095 & 15.44 & 23.33 & 38.89 \\
Dense & Fixed & 0.00 & 0.00 & 1.000 & 0.00 & 0.00 & 42.96 \\
Dense & Budget-only & 7.52 & 2.78 & 1.059 & 7.65 & 15.00 & 41.23 \\
Dense & Length-only & 14.52 & 6.67 & 1.087 & 14.43 & 47.78 & 40.37 \\
LongLLMLingua & DiffContext & 6.00 & 1.11 & 1.054 & 6.09 & 6.67 & 42.33 \\
LongLLMLingua & Fixed & 0.00 & 0.00 & 1.000 & 0.00 & 0.00 & 42.96 \\
LongLLMLingua & Budget-only & 3.96 & 2.78 & 1.031 & 4.03 & 4.44 & 40.79 \\
LongLLMLingua & Length-only & 8.54 & 2.22 & 1.070 & 8.66 & 9.44 & 41.47 \\
Selective Context & DiffContext & 8.11 & 6.67 & 1.049 & 8.39 & 22.22 & 39.06 \\
Selective Context & Fixed & 0.00 & 0.00 & 1.000 & 0.00 & 0.00 & 42.96 \\
Selective Context & Budget-only & 3.84 & 1.67 & 1.033 & 3.89 & 21.67 & 43.07 \\
Selective Context & Length-only & 1.63 & 1.11 & 1.015 & 1.75 & 9.44 & 42.77 \\
RECOMP & DiffContext & 15.58 & 2.22 & 1.127 & 15.93 & 35.56 & 42.31 \\
RECOMP & Fixed & 0.00 & 0.00 & 1.000 & 0.00 & 0.00 & 42.96 \\
RECOMP & Budget-only & 24.03 & 4.44 & 1.166 & 24.57 & 53.89 & 42.48 \\
RECOMP & Length-only & 9.58 & 1.67 & 1.082 & 9.84 & 32.22 & 45.71 \\
\bottomrule
\end{tabular}
\end{adjustbox}
\end{table}

\begin{table}[t]
\centering
\footnotesize
\setlength{\tabcolsep}{3pt}
\caption{Complete certified-policy results on ProcessBench. CTS, Harm, TRed, Coverage, and task Score are percentages. The dimensionless $T^{\mathrm{rel}}_{0.10}$ uses the configuration's certified fixed-budget policy as reference (1).}
\label{tab:complete_policy_processbench}
\begin{adjustbox}{max width=\linewidth}
\begin{tabular}{cccccccc}
\toprule
Compressor & Policy & CTS & Harm & $T^{\mathrm{rel}}_{0.10}$ & TRed & Coverage & Score \\
\midrule
Dense & DiffContext & 5.06 & 2.78 & 1.040 & 6.33 & 8.33 & 46.67 \\
Dense & Fixed & 0.00 & 0.00 & 1.000 & 0.00 & 0.00 & 48.33 \\
Dense & Budget-only & 8.68 & 4.44 & 1.060 & 10.94 & 14.44 & 45.56 \\
Dense & Length-only & 6.42 & 2.78 & 1.050 & 7.74 & 10.00 & 47.78 \\
LongLLMLingua & DiffContext & 0.74 & 0.00 & 1.007 & 0.87 & 1.11 & 48.33 \\
LongLLMLingua & Fixed & 0.00 & 0.00 & 1.000 & 0.00 & 0.00 & 48.33 \\
LongLLMLingua & Budget-only & 1.58 & 0.00 & 1.016 & 1.95 & 2.78 & 48.33 \\
LongLLMLingua & Length-only & 8.69 & 6.11 & 1.054 & 10.64 & 14.44 & 43.89 \\
Selective Context & DiffContext & 0.00 & 0.00 & 1.000 & 0.00 & 0.00 & 48.33 \\
Selective Context & Fixed & 0.00 & 0.00 & 1.000 & 0.00 & 0.00 & 48.33 \\
Selective Context & Budget-only & 7.87 & 5.00 & 1.052 & 10.04 & 14.44 & 43.33 \\
Selective Context & Length-only & 9.37 & 5.00 & 1.062 & 11.44 & 15.56 & 45.00 \\
\bottomrule
\end{tabular}
\end{adjustbox}
\end{table}

\begin{table}[t]
\centering
\footnotesize
\setlength{\tabcolsep}{3pt}
\caption{Observed DiffContext harm counts and inputs assigned full context by both DiffContext and certified fixed.}
\label{tab:failure_summary}
\begin{adjustbox}{max width=\linewidth}
\begin{tabular}{cccc}
\toprule
Dataset & Compressor & Harm cases & Both full \\
\midrule
\multirow{5}{*}{HotpotQA} & BM25 & 12 & 81 \\
 & Dense & 10 & 104 \\
 & LongLLMLingua & 4 & 172 \\
 & Selective Context & 12 & 110 \\
 & RECOMP & 14 & 0 \\
\multirow{4}{*}{MuSiQue} & Dense & 11 & 138 \\
 & LongLLMLingua & 2 & 168 \\
 & Selective Context & 12 & 140 \\
 & RECOMP & 4 & 116 \\
\multirow{3}{*}{ProcessBench} & Dense & 5 & 165 \\
 & LongLLMLingua & 0 & 178 \\
 & Selective Context & 0 & 180 \\
\bottomrule
\end{tabular}
\end{adjustbox}
\end{table}

Table~\ref{tab:relative_score} collects the relative scores for all six main comparison policies, including fit-only selection, and reports configuration-level win, tie, and loss counts.
\begin{table}[t]
\centering
\small
\setlength{\tabcolsep}{4pt}
\caption{Dimensionless relative scores $T^{\mathrm{rel}}_{0.10}$ for all twelve configurations, recomputed from the displayed aggregate CTS and Harm. Each row uses its certified fixed-budget policy as reference (1). Higher is preferred under the risk-priority scoring rule. These point estimates do not establish risk certification or statistical significance.}
\label{tab:relative_score}
\begin{adjustbox}{max width=\linewidth}
\begin{tabular}{llrrrrrr}
\toprule
Dataset & Compressor & Fixed 0.25 & Fixed 0.50 & Fixed 0.75 & Certified fixed & Fit-only & DiffContext \\
\midrule
\multirow{5}{*}{HotpotQA}
& BM25 & 0.474 & 1.260 & 1.144 & 1.000 & 1.202 & 1.136 \\
& Dense & 0.450 & 0.667 & 1.167 & 1.000 & 0.581 & 1.093 \\
& LongLLMLingua & 0.214 & 0.247 & 0.391 & 1.000 & 0.667 & 1.025 \\
& Selective Context & 0.305 & 0.514 & 1.109 & 1.000 & 0.529 & 1.089 \\
& RECOMP & 0.510 & 1.000 & 0.934 & 1.000 & 1.015 & 1.006 \\
\midrule
\multirow{4}{*}{MuSiQue}
& Dense & 0.400 & 0.643 & 1.134 & 1.000 & 0.581 & 1.095 \\
& LongLLMLingua & 0.231 & 0.247 & 0.321 & 1.000 & 0.621 & 1.054 \\
& Selective Context & 0.237 & 0.340 & 0.857 & 1.000 & 0.600 & 1.049 \\
& RECOMP & 0.546 & 0.947 & 1.116 & 1.000 & 0.900 & 1.127 \\
\midrule
\multirow{3}{*}{ProcessBench}
& Dense & 0.273 & 0.290 & 0.375 & 1.000 & 0.621 & 1.040 \\
& LongLLMLingua & 0.225 & 0.231 & 0.237 & 1.000 & 1.055 & 1.007 \\
& Selective Context & 0.254 & 0.281 & 0.360 & 1.000 & 0.643 & 1.000 \\
\midrule
\multicolumn{2}{l}{Mean across configurations} & 0.343 & 0.556 & 0.762 & 1.000 & 0.751 & 1.060 \\
\multicolumn{2}{l}{DiffContext wins / ties / losses} & 12 / 0 / 0 & 11 / 0 / 1 & 8 / 0 / 4 & 11 / 1 / 0 & 9 / 0 / 3 & --- \\
\bottomrule
\end{tabular}
\end{adjustbox}
\end{table}

\subsection{Feature-Control Construction}
\begin{figure}[t]
\centering
\includegraphics[width=0.95\linewidth]{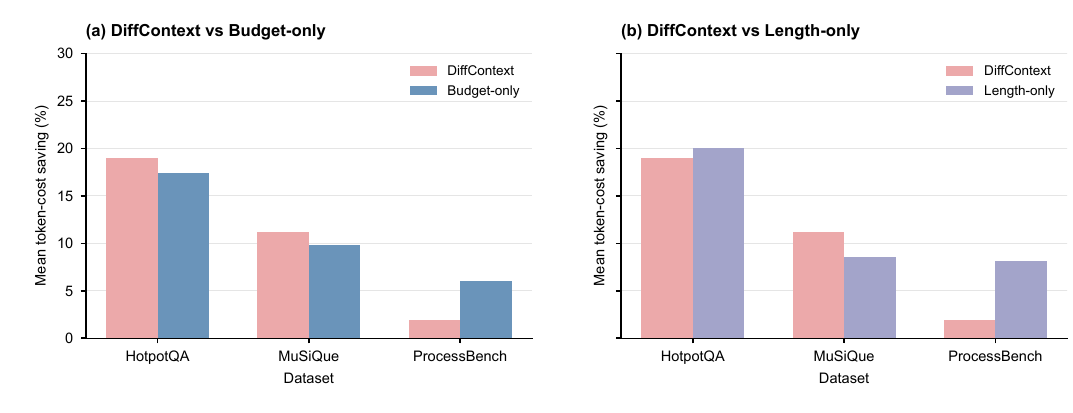}
\caption{Token-cost saving (CTS) by dataset under the same independent certification protocol. (a) DiffContext (pink) versus Budget-only (blue). (b) DiffContext (pink) versus Length-only (purple). Bars average configuration-level test CTS equally across the five HotpotQA, four MuSiQue, and three ProcessBench compressors; each configuration uses 180 matched test inputs. These descriptive means do not represent uncertainty intervals. Observed harm and complete per-configuration results are reported in Table~\ref{tab:input_feature_ablation_cts}.}
\label{fig:feature_controls}
\end{figure}

Budget-only estimates its budget-specific risks from the empirical prevalence of fit labels. Because it retains the input-dependent cost branch, constant risk predictions at a given budget need not produce identical decisions across inputs. Length-only selects a learner and Platt map from the same search space as the rich-feature predictor. Both controls undergo the same candidate construction and independent risk certification as DiffContext. Figure~\ref{fig:feature_controls} compares dataset-level mean test CTS, and Table~\ref{tab:input_feature_ablation_cts} reports all configuration-level results. Across the twelve configurations, DiffContext, Budget-only, and Length-only achieve mean CTS of 12.14\%, 12.03\%, and 13.26\%, with mean observed harm of 3.98\%, 4.07\%, and 4.68\%, respectively. Simple prediction signals therefore recover similar savings. The full feature set yields slightly lower mean observed harm but lower savings than Length-only, reflecting different savings--harm trade-offs.

\begin{table}[t]
\centering
\footnotesize
\setlength{\tabcolsep}{2.5pt}
\caption{Input-feature ablations under the same certification protocol. CTS and Harm are percentages on 180 matched test inputs per configuration; the relative score is dimensionless. CTS is token-cost saving, Harm is observed compression-induced harm, and $T^{\mathrm{rel}}_{0.10}$ is normalized to the configuration's certified fixed-budget policy (1). Budget-only and Length-only restrict harm-predictor features while retaining the cost estimator and the original fitting and policy-selection pipeline.}
\label{tab:input_feature_ablation_cts}
\begin{adjustbox}{max width=\linewidth}
\begin{tabular}{ll*{9}{r}}
\toprule
\multirow{2}{*}{Dataset} & \multirow{2}{*}{Compressor} & \multicolumn{3}{c}{DiffContext} & \multicolumn{3}{c}{Budget-only} & \multicolumn{3}{c}{Length-only} \\
\cmidrule(lr){3-5}\cmidrule(lr){6-8}\cmidrule(lr){9-11}
 & & CTS $\uparrow$ & Harm $\downarrow$ & $T^{\mathrm{rel}}_{0.10}\uparrow$ & CTS $\uparrow$ & Harm $\downarrow$ & $T^{\mathrm{rel}}_{0.10}\uparrow$ & CTS $\uparrow$ & Harm $\downarrow$ & $T^{\mathrm{rel}}_{0.10}\uparrow$ \\
\midrule
\multirow{5}{*}{HotpotQA} & BM25 & 22.66 & 6.67 & 1.136 & 21.51 & 7.22 & 1.125 & 17.95 & 6.11 & 1.111 \\
 & Dense & 14.47 & 5.56 & 1.093 & 7.35 & 2.78 & 1.058 & 18.12 & 4.44 & 1.125 \\
 & LongLLMLingua & 3.07 & 2.22 & 1.025 & 1.95 & 1.11 & 1.018 & 9.74 & 7.78 & 1.055 \\
 & Selective Context & 14.88 & 6.67 & 1.089 & 12.71 & 6.67 & 1.076 & 15.76 & 5.56 & 1.101 \\
 & RECOMP & 39.81 & 7.78 & 1.006 & 43.33 & 10.00 & 1.000 & 38.86 & 6.67 & 1.014 \\
\midrule
\multirow{4}{*}{MuSiQue} & Dense & 15.29 & 6.11 & 1.095 & 7.52 & 2.78 & 1.059 & 14.52 & 6.67 & 1.087 \\
 & LongLLMLingua & 6.00 & 1.11 & 1.054 & 3.96 & 2.78 & 1.031 & 8.54 & 2.22 & 1.070 \\
 & Selective Context & 8.11 & 6.67 & 1.049 & 3.84 & 1.67 & 1.033 & 1.63 & 1.11 & 1.015 \\
 & RECOMP & 15.58 & 2.22 & 1.127 & 24.03 & 4.44 & 1.166 & 9.58 & 1.67 & 1.082 \\
\midrule
\multirow{3}{*}{ProcessBench} & Dense & 5.06 & 2.78 & 1.040 & 8.68 & 4.44 & 1.060 & 6.42 & 2.78 & 1.050 \\
 & LongLLMLingua & 0.74 & 0.00 & 1.007 & 1.58 & 0.00 & 1.016 & 8.69 & 6.11 & 1.054 \\
 & Selective Context & 0.00 & 0.00 & 1.000 & 7.87 & 5.00 & 1.052 & 9.37 & 5.00 & 1.062 \\
\bottomrule
\end{tabular}
\end{adjustbox}
\end{table}

\paragraph{Budget-allocation differences.}
On HotpotQA--Dense and HotpotQA--Selective Context, Length-only achieves both higher CTS and lower observed harm. Table~\ref{tab:budget_disagreements} separates inputs by which policy applies stronger compression. Length-only gains more savings on its more-compressed subset than it forgoes on the subset compressed more by DiffContext. Its net CTS advantages are 3.65 and 0.88 percentage points, respectively, with two fewer harm events in each configuration.

\begin{table}[t]
\centering
\small
\setlength{\tabcolsep}{4pt}
\caption{Budget disagreements between Length-only and DiffContext. Each row groups inputs compressed more strongly by the named policy. Unique harm counts events occurring only under that policy within the group. CTS contribution measures the group's contribution to the named policy's overall CTS advantage, in percentage points over all 180 test inputs. Net differences use unrounded values.}
\label{tab:budget_disagreements}
\begin{adjustbox}{max width=\linewidth}
\begin{tabular}{llrrr}
\toprule
Configuration & More compression by & Inputs & \shortstack{Unique\\harm} & \shortstack{CTS contribution\\(pp)} \\
\midrule
HotpotQA--Dense & Length-only & 46 & 4 & 8.03 \\
HotpotQA--Dense & DiffContext & 25 & 6 & 4.38 \\
HotpotQA--Selective Context & Length-only & 81 & 7 & 9.56 \\
HotpotQA--Selective Context & DiffContext & 58 & 9 & 8.69 \\
\bottomrule
\end{tabular}
\end{adjustbox}
\end{table}

\begin{table}[!htbp]
\centering
\small
\setlength{\tabcolsep}{4pt}
\caption{Policy-construction comparison using the same predictor, original budget set, and independent certification procedure. Values are means over twelve configurations.}
\label{tab:threshold_control}
\begin{adjustbox}{max width=\linewidth}
\begin{tabular}{lrr}
\toprule
Method & CTS (\%) & Observed harm (\%) \\
\midrule
Predicted-harm-threshold control & 6.26 & 2.08 \\
DiffContext & 12.14 & 3.98 \\
\bottomrule
\end{tabular}
\end{adjustbox}
\end{table}

\subsection{Evaluation Records}
The unified-grid comparison retains the existing fit, calibration, and test input IDs. Available input--budget outcomes and full-context references are reused, and missing outcomes at the added budgets are evaluated to complete the grid. The original model search and candidate-construction rule are retained. The unified-grid and risk-limit analyses are retrospective analyses of these existing splits.

\subsection{Predicted-harm-threshold control}
\label{app:threshold_control}

This control uses the same fitted harm predictor, cost estimator, data splits, and original budget set as DiffContext. For a threshold $\tau$, it selects the compressed budget with the lowest predicted cost among those satisfying $\hat r_\theta(\phi(z),b)\leq\tau$, or full context if none qualifies. The thresholds $\{0,0.05,\ldots,1\}$ and their increasing testing order are fixed before calibration. The same fixed-sequence procedure selects the last passing policy, with full context as fallback.

Across twelve configurations, the threshold control achieves mean CTS of 6.26\% and mean observed harm of 2.08\%, compared with 12.14\% and 3.98\% for DiffContext. Holding the predictor fixed, the cost-weighted rule obtains 5.88 percentage points more savings under the same certification requirement, with higher observed harm.

\begin{table}[!htbp]
\centering
\small
\setlength{\tabcolsep}{4pt}
\caption{Fixed-grid sensitivity across twelve configurations. The finer grid adds four retention ratios; DiffContext uses its original grid.}
\label{tab:finer_grid}
\begin{adjustbox}{max width=\linewidth}
\begin{tabular}{lrr}
\toprule
Method & CTS (\%) & Observed harm (\%) \\
\midrule
Original certified fixed grid & 3.61 & 0.83 \\
Finer certified fixed grid & 8.56 & 2.92 \\
DiffContext & 12.14 & 3.98 \\
\bottomrule
\end{tabular}
\end{adjustbox}
\end{table}

\subsection{Finer fixed-budget grid}
\label{app:finer_grid}

We extend the fixed-budget grid with retention ratios 0.80, 0.85, 0.90, and 0.95. Calibration tests the sequence $0.95,0.90,0.85,0.80,0.75,0.50,0.25$, stopping at the first failure. The calibration input IDs, risk limit $\alpha=0.10$, and error level $\delta=0.01$ are unchanged. DiffContext retains its original budget set.

As shown in Table~\ref{tab:finer_grid}, the finer grid raises mean fixed-budget CTS from 3.61\% to 8.56\%, reducing the difference from DiffContext to 3.58 percentage points. The comparison varies across configurations: on HotpotQA--Dense, the selected fixed budget 0.80 achieves 23.21\% CTS versus 14.47\% for DiffContext, with both showing 5.56\% observed harm.

\FloatBarrier
\section{Calibration Outcomes and Risk-Limit Sensitivity}
\label{app:sensitivity}
Table~\ref{tab:calibration_audit} reports the selected policies' calibration outcomes at the main 10\% limit. With 180 calibration inputs and $\delta=0.01$, eight harm events give an upper bound of approximately 9.42\%, while nine give approximately 10.15\%. A candidate with eight events passes, whereas one with nine fails certification. The zero-risk full-context fallback is known from the harm definition and does not require estimation.
For HotpotQA--Dense, the first fixed-budget candidate, $b=0.75$, incurs 15 harm events among 180 calibration inputs. Its one-sided 99\% Clopper--Pearson upper bound is 14.37\%, exceeding the 10\% risk limit. Testing therefore stops before budgets 0.50 and 0.25, and the procedure returns full context. The 6.67\% harm reported for Fixed 0.75 in Table 1 is measured on the independent test set.
\begin{table}[t]
\centering
\scriptsize
\caption{Selected calibration outcomes at $\alpha=0.10$, $\delta=0.01$, and $n=180$. Rank refers to the frozen DiffContext sequence. Full-context fallback has known zero harm; other upper bounds are one-sided Clopper--Pearson bounds.}
\label{tab:calibration_audit}
\begin{adjustbox}{max width=\linewidth}
\begin{tabular}{cccccc}
\toprule
Dataset & Compressor & Policy & Selection & Harm count & Upper bound (\%) \\
\midrule
\multirow{10}{*}{HotpotQA} & BM25 & DiffContext & Rank 7 & 7 & 8.67 \\
 & BM25 & Certified fixed & Full & 0 & 0.00 \\
 & Dense & DiffContext & Rank 5 & 7 & 8.67 \\
 & Dense & Certified fixed & Full & 0 & 0.00 \\
 & LongLLMLingua & DiffContext & Rank 2 & 4 & 6.31 \\
 & LongLLMLingua & Certified fixed & Full & 0 & 0.00 \\
 & Selective Context & DiffContext & Rank 5 & 8 & 9.42 \\
 & Selective Context & Certified fixed & Full & 0 & 0.00 \\
 & RECOMP & DiffContext & Rank 10 & 7 & 8.67 \\
 & RECOMP & Certified fixed & 0.50 & 8 & 9.42 \\
\multirow{8}{*}{MuSiQue} & Dense & DiffContext & Rank 5 & 7 & 8.67 \\
 & Dense & Certified fixed & Full & 0 & 0.00 \\
 & LongLLMLingua & DiffContext & Rank 2 & 3 & 5.47 \\
 & LongLLMLingua & Certified fixed & Full & 0 & 0.00 \\
 & Selective Context & DiffContext & Rank 2 & 8 & 9.42 \\
 & Selective Context & Certified fixed & Full & 0 & 0.00 \\
 & RECOMP & DiffContext & Rank 5 & 8 & 9.42 \\
 & RECOMP & Certified fixed & Full & 0 & 0.00 \\
\multirow{6}{*}{ProcessBench} & Dense & DiffContext & Rank 2 & 7 & 8.67 \\
 & Dense & Certified fixed & Full & 0 & 0.00 \\
 & LongLLMLingua & DiffContext & Rank 1 & 1 & 3.63 \\
 & LongLLMLingua & Certified fixed & Full & 0 & 0.00 \\
 & Selective Context & DiffContext & Rank 1 & 0 & 2.53 \\
 & Selective Context & Certified fixed & Full & 0 & 0.00 \\
\bottomrule
\end{tabular}
\end{adjustbox}
\end{table}

Risk-limit sensitivity varies $\alpha$ over $\{0.03,0.05,0.075,0.10\}$ while retaining $\epsilon=0.10$, $\delta=0.01$, fitted predictors, and the original candidate order. At each limit, the procedure starts at the beginning of the sequence, stops at the first failed test, and returns the last passing policy or full context. Its performance is then measured on the matched test inputs. The reported CTS and harm in Table~\ref{tab:alpha_sensitivity} are test outcomes; selection uses calibration outcomes.

\begin{figure}[H]
\centering
\includegraphics[width=\linewidth]{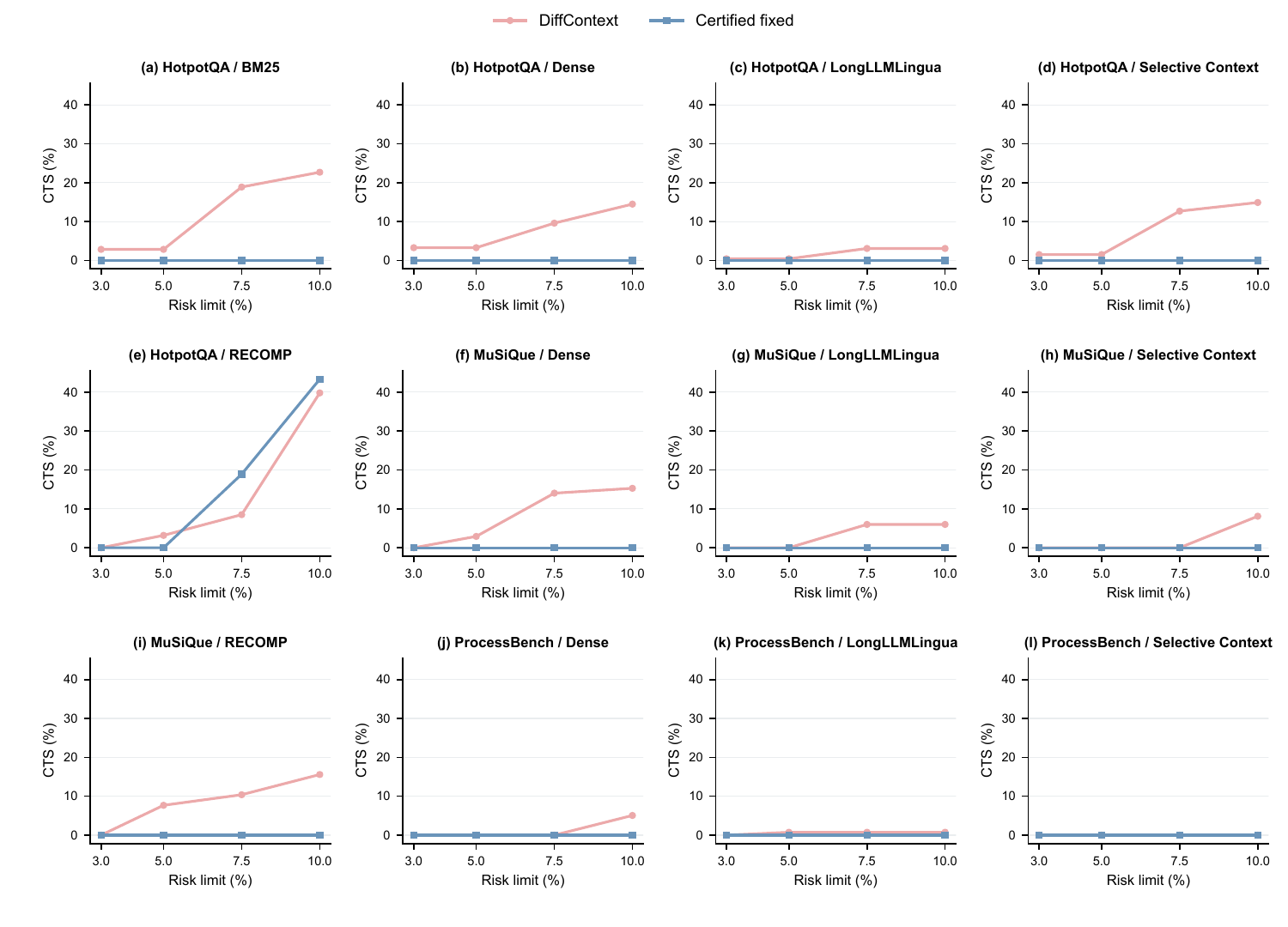}
\caption{Configuration-level test CTS at certified risk limits of 3\%, 5\%, 7.5\%, and 10\%, corresponding to the dataset averages in Figure~\ref{fig:calibration_tradeoff}. Higher CTS indicates greater token savings. Candidate families and fitted predictors are held fixed; policies are recalibrated at each limit with $\delta=0.01$. Lines connect evaluated settings.}
\label{fig:risk_grid_details}
\end{figure}

Figure~\ref{fig:risk_grid_details} shows all twelve configurations separately. The main figure averages their CTS values within each dataset, giving each compressor equal weight. Markers identify the four evaluated risk limits; connecting lines are visual guides. The certification guarantee applies separately at each fixed risk limit.

\begin{table}[H]
\centering
\scriptsize
\setlength{\tabcolsep}{3pt}
\caption{Risk-limit sensitivity with frozen candidates. Values are test CTS / test harm (percent), following calibration at each stated risk limit.}
\label{tab:alpha_sensitivity}
\begin{adjustbox}{max width=\linewidth}
\begin{tabular}{ccccccc}
\toprule
Dataset & Compressor & Policy & 3\% & 5\% & 7.5\% & 10\% \\
\midrule
\multirow{10}{*}{HotpotQA} & BM25 & DiffContext & 2.83 / 0.56 & 2.83 / 0.56 & 18.86 / 5.56 & 22.66 / 6.67 \\
 & BM25 & Certified fixed & 0.00 / 0.00 & 0.00 / 0.00 & 0.00 / 0.00 & 0.00 / 0.00 \\
 & Dense & DiffContext & 3.26 / 0.00 & 3.26 / 0.00 & 9.58 / 3.33 & 14.47 / 5.56 \\
 & Dense & Certified fixed & 0.00 / 0.00 & 0.00 / 0.00 & 0.00 / 0.00 & 0.00 / 0.00 \\
 & LongLLMLingua & DiffContext & 0.41 / 0.56 & 0.41 / 0.56 & 3.07 / 2.22 & 3.07 / 2.22 \\
 & LongLLMLingua & Certified fixed & 0.00 / 0.00 & 0.00 / 0.00 & 0.00 / 0.00 & 0.00 / 0.00 \\
 & Selective Context & DiffContext & 1.50 / 0.56 & 1.50 / 0.56 & 12.67 / 4.44 & 14.88 / 6.67 \\
 & Selective Context & Certified fixed & 0.00 / 0.00 & 0.00 / 0.00 & 0.00 / 0.00 & 0.00 / 0.00 \\
 & RECOMP & DiffContext & 0.00 / 0.00 & 3.19 / 1.67 & 8.51 / 2.78 & 39.81 / 7.78 \\
 & RECOMP & Certified fixed & 0.00 / 0.00 & 0.00 / 0.00 & 18.91 / 3.89 & 43.33 / 10.00 \\
\multirow{8}{*}{MuSiQue} & Dense & DiffContext & 0.00 / 0.00 & 2.92 / 0.56 & 14.04 / 5.00 & 15.29 / 6.11 \\
 & Dense & Certified fixed & 0.00 / 0.00 & 0.00 / 0.00 & 0.00 / 0.00 & 0.00 / 0.00 \\
 & LongLLMLingua & DiffContext & 0.00 / 0.00 & 0.00 / 0.00 & 6.00 / 1.11 & 6.00 / 1.11 \\
 & LongLLMLingua & Certified fixed & 0.00 / 0.00 & 0.00 / 0.00 & 0.00 / 0.00 & 0.00 / 0.00 \\
 & Selective Context & DiffContext & 0.00 / 0.00 & 0.00 / 0.00 & 0.00 / 0.00 & 8.11 / 6.67 \\
 & Selective Context & Certified fixed & 0.00 / 0.00 & 0.00 / 0.00 & 0.00 / 0.00 & 0.00 / 0.00 \\
 & RECOMP & DiffContext & 0.00 / 0.00 & 7.67 / 1.11 & 10.39 / 1.67 & 15.58 / 2.22 \\
 & RECOMP & Certified fixed & 0.00 / 0.00 & 0.00 / 0.00 & 0.00 / 0.00 & 0.00 / 0.00 \\
\multirow{6}{*}{ProcessBench} & Dense & DiffContext & 0.00 / 0.00 & 0.00 / 0.00 & 0.00 / 0.00 & 5.06 / 2.78 \\
 & Dense & Certified fixed & 0.00 / 0.00 & 0.00 / 0.00 & 0.00 / 0.00 & 0.00 / 0.00 \\
 & LongLLMLingua & DiffContext & 0.00 / 0.00 & 0.74 / 0.00 & 0.74 / 0.00 & 0.74 / 0.00 \\
 & LongLLMLingua & Certified fixed & 0.00 / 0.00 & 0.00 / 0.00 & 0.00 / 0.00 & 0.00 / 0.00 \\
 & Selective Context & DiffContext & 0.00 / 0.00 & 0.00 / 0.00 & 0.00 / 0.00 & 0.00 / 0.00 \\
 & Selective Context & Certified fixed & 0.00 / 0.00 & 0.00 / 0.00 & 0.00 / 0.00 & 0.00 / 0.00 \\
\bottomrule
\end{tabular}
\end{adjustbox}
\end{table}

\FloatBarrier
\section{Task-Model Expenditure and Fit-Label Amortization}
\label{app:deployment_cost}
\subsection{Token Pricing}
\label{token_pricing}
The pricing scenario uses USD 0.115 per million input tokens and USD 0.287 per million output tokens. For instance $i$ and policy $\pi$, the task-model expenditure is
\begin{equation}
d_i^\pi=\frac{0.115\,N_{i,\mathrm{in}}^\pi+0.287\,N_{i,\mathrm{out}}^\pi}{10^6}.
\end{equation}
These prices are accounting assumptions. Let $\bar d_\pi=n^{-1}\sum_i d_i^\pi$ and define $\bar d_{\mathrm{full}}$ analogously. The online expenditure ratio is $\bar d_\pi/\bar d_{\mathrm{full}}$. Unlike CTS, it uses separately priced input and output tokens and is a ratio of aggregate expenditure. Table~\ref{tab:deployment_components} gives the mean per-input amounts and their ratios.

\begin{table}[H]
\centering
\footnotesize
\setlength{\tabcolsep}{8pt}
\renewcommand{\arraystretch}{1.15}
\caption{Mean task-model token expenditure per input (USD) and the online/full-context ratio. This table excludes compressor compute.}
\label{tab:deployment_components}
\begin{adjustbox}{max width=\linewidth}
\begin{tabular}{ccccc}
\toprule
Dataset & Compressor & Full (USD) & Online (USD) & Ratio \\
\midrule
\multirow{5}{*}{HotpotQA} & BM25 & 0.000169 & 0.000128 & 0.757 \\
 & Dense & 0.000169 & 0.000147 & 0.871 \\
 & LongLLMLingua & 0.000169 & 0.000164 & 0.969 \\
 & Selective Context & 0.000169 & 0.000143 & 0.845 \\
 & RECOMP & 0.000169 & 0.000104 & 0.613 \\
\multirow{4}{*}{MuSiQue} & Dense & 0.000315 & 0.000257 & 0.818 \\
 & LongLLMLingua & 0.000315 & 0.000287 & 0.911 \\
 & Selective Context & 0.000315 & 0.000283 & 0.899 \\
 & RECOMP & 0.000315 & 0.000272 & 0.865 \\
\multirow{3}{*}{ProcessBench} & Dense & 0.001035 & 0.000973 & 0.940 \\
 & LongLLMLingua & 0.001035 & 0.001021 & 0.986 \\
 & Selective Context & 0.001035 & 0.001035 & 1.000 \\
\bottomrule
\end{tabular}
\end{adjustbox}
\end{table}

\begin{table}[h]
\centering
\small
\setlength{\tabcolsep}{4pt}
\caption{Offline fitting and calibration API expenditure and break-even deployment volume under the stated token prices. Local execution incurs no additional usage charges in the experimental environment. Break-even volumes use unrounded costs.}
\label{tab:complete_break_even}
\begin{adjustbox}{max width=\linewidth}
\begin{tabular}{llrr}
\toprule
Dataset & Compressor & \shortstack{Offline API cost\\(USD)} & \shortstack{Break-even\\requests} \\
\midrule
HotpotQA & BM25 & 0.177717 & 4,329 \\
HotpotQA & Dense & 0.115772 & 5,305 \\
HotpotQA & LongLLMLingua & 0.098621 & 18,851 \\
HotpotQA & Selective Context & 0.129125 & 4,936 \\
HotpotQA & RECOMP & 0.125501 & 1,917 \\
MuSiQue & Dense & 0.209162 & 3,645 \\
MuSiQue & LongLLMLingua & 0.158176 & 5,638 \\
MuSiQue & Selective Context & 0.344709 & 10,837 \\
MuSiQue & RECOMP & 0.335341 & 7,880 \\
ProcessBench & Dense & 0.736880 & 11,905 \\
ProcessBench & LongLLMLingua & 0.711566 & 49,922 \\
ProcessBench & Selective Context & 0.792775 & No finite break-even \\
\bottomrule
\end{tabular}
\end{adjustbox}
\end{table}

\subsection{Offline preparation and execution costs}

Let $F_{\mathrm{fit}}$ and $F_{\mathrm{cal}}$ denote task-model API expenditure for fitting and independent calibration. Each input--budget evaluation is counted once and reused across candidate policies. Let $F_{\mathrm{other}}$ include additional offline compression, fitting, and certification charges, and define
\[F_{\mathrm{offline}}=F_{\mathrm{fit}}+F_{\mathrm{cal}}+F_{\mathrm{other}}.\]

And let $\bar g_{\mathrm{online}}$ denote mean per-request charges for compression, feature extraction, and budget selection, in addition to the task-model expenditure $\bar d_\pi$. For deployment volume $N$, the amortized expenditure ratio is
\begin{equation}
A(N)=\frac{\bar d_\pi+\bar g_{\mathrm{online}}+F_{\mathrm{offline}}/N}{\bar d_{\mathrm{full}}}.
\label{eq:complete_amortization}
\end{equation}
When $\bar d_{\mathrm{full}}-\bar d_\pi-\bar g_{\mathrm{online}}>0$, the break-even volume is
\begin{equation}
N^*=\left\lceil\frac{F_{\mathrm{offline}}}{\bar d_{\mathrm{full}}-\bar d_\pi-\bar g_{\mathrm{online}}}\right\rceil.
\label{eq:complete_break_even}
\end{equation}
Otherwise, positive offline expenditure has no finite break-even volume.

Table~\ref{tab:complete_break_even} reports direct usage charges under the token prices in Appendix~\ref{token_pricing}. For HotpotQA--Dense, fitting and calibration cost USD 0.115771859, while mean task-model savings are USD 0.000021823839 per request, yielding a break-even volume of 5,305 requests. These quantities use recorded token usage; the ledger counts reusable evaluations rather than all historical development runs.


\begin{thebibliography}{28}
\providecommand{\natexlab}[1]{#1}
\providecommand{\url}[1]{\texttt{#1}}
\expandafter\ifx\csname urlstyle\endcsname\relax
  \providecommand{\doi}[1]{doi: #1}\else
  \providecommand{\doi}{doi: \begingroup \urlstyle{rm}\Url}\fi

\bibitem[Angelopoulos et~al.(2024)Angelopoulos, Bates, Fisch, Lei, and
  Schuster]{angelopoulos2024conformal}
Anastasios Angelopoulos, Stephen Bates, Adam Fisch, Lihua Lei, and Tal
  Schuster.
\newblock Conformal risk control.
\newblock In \emph{International conference on learning representations},
  volume 2024, pp.\  55198--55218, 2024.

\bibitem[Angelopoulos et~al.(2025)Angelopoulos, Bates, Cand{\`e}s, Jordan, and
  Lei]{angelopoulos2025learn}
Anastasios~N Angelopoulos, Stephen Bates, Emmanuel~J Cand{\`e}s, Michael~I
  Jordan, and Lihua Lei.
\newblock Learn then test: Calibrating predictive algorithms to achieve risk
  control.
\newblock \emph{The Annals of Applied Statistics}, 19\penalty0 (2):\penalty0
  1641--1662, 2025.

\bibitem[Bai et~al.(2024)Bai, Lv, Zhang, Lyu, Tang, Huang, Du, Liu, Zeng, Hou,
  et~al.]{bai2024longbench}
Yushi Bai, Xin Lv, Jiajie Zhang, Hongchang Lyu, Jiankai Tang, Zhidian Huang,
  Zhengxiao Du, Xiao Liu, Aohan Zeng, Lei Hou, et~al.
\newblock Longbench: A bilingual, multitask benchmark for long context
  understanding.
\newblock In \emph{Proceedings of the 62nd annual meeting of the association
  for computational linguistics (volume 1: Long papers)}, pp.\  3119--3137,
  2024.

\bibitem[Cheng et~al.(2024)Cheng, Wang, Zhang, Ge, Chen, Wei, Zhang, and
  Zhao]{cheng2024xrag}
Xin Cheng, Xun Wang, Xingxing Zhang, Tao Ge, Si-Qing Chen, Furu Wei, Huishuai
  Zhang, and Dongyan Zhao.
\newblock xrag: Extreme context compression for retrieval-augmented generation
  with one token.
\newblock \emph{Advances in Neural Information Processing Systems},
  37:\penalty0 109487--109516, 2024.

\bibitem[Chung et~al.(2024)Chung, Cui, Liu, Huang, Shi, and
  Yeung]{chung2024selection}
Tsz~Ting Chung, Leyang Cui, Lemao Liu, Xinting Huang, Shuming Shi, and Dit-Yan
  Yeung.
\newblock Selection-p: Self-supervised task-agnostic prompt compression for
  faithfulness and transferability.
\newblock In \emph{Findings of the Association for Computational Linguistics:
  EMNLP 2024}, pp.\  11057--11070, 2024.

\bibitem[Jiang et~al.(2023)Jiang, Wu, Lin, Yang, and Qiu]{jiang2023llmlingua}
Huiqiang Jiang, Qianhui Wu, Chin-Yew Lin, Yuqing Yang, and Lili Qiu.
\newblock Llmlingua: Compressing prompts for accelerated inference of large
  language models.
\newblock In \emph{Proceedings of the 2023 conference on empirical methods in
  natural language processing}, pp.\  13358--13376, 2023.

\bibitem[Jiang et~al.(2024)Jiang, Wu, Luo, Li, Lin, Yang, and
  Qiu]{jiang2024longllmlingua}
Huiqiang Jiang, Qianhui Wu, Xufang Luo, Dongsheng Li, Chin-Yew Lin, Yuqing
  Yang, and Lili Qiu.
\newblock Longllmlingua: Accelerating and enhancing llms in long context
  scenarios via prompt compression.
\newblock In \emph{Proceedings of the 62nd Annual Meeting of the Association
  for Computational Linguistics (Volume 1: Long Papers)}, pp.\  1658--1677,
  2024.

\bibitem[Lee et~al.(2024)Lee, Chen, Furuta, Canny, and Fischer]{lee2024human}
Kuang-Huei Lee, Xinyun Chen, Hiroki Furuta, John Canny, and Ian Fischer.
\newblock A human-inspired reading agent with gist memory of very long
  contexts.
\newblock \emph{arXiv preprint arXiv:2402.09727}, 2024.

\bibitem[Li et~al.(2023)Li, Dong, Guerin, and Lin]{li2023compressing}
Yucheng Li, Bo~Dong, Frank Guerin, and Chenghua Lin.
\newblock Compressing context to enhance inference efficiency of large language
  models.
\newblock In \emph{Proceedings of the 2023 conference on empirical methods in
  natural language processing}, pp.\  6342--6353, 2023.

\bibitem[Li et~al.(2025)Li, Liu, Su, and Collier]{li2025prompt}
Zongqian Li, Yinhong Liu, Yixuan Su, and Nigel Collier.
\newblock Prompt compression for large language models: A survey.
\newblock In \emph{Proceedings of the 2025 Conference of the Nations of the
  Americas Chapter of the Association for Computational Linguistics: Human
  Language Technologies (Volume 1: Long Papers)}, pp.\  7182--7195, 2025.

\bibitem[Liskavets et~al.(2025)Liskavets, Ushakov, Roy, Klibanov, Etemad, and
  Luke]{liskavets2025prompt}
Barys Liskavets, Maxim Ushakov, Shuvendu Roy, Mark Klibanov, Ali Etemad, and
  Shane~K Luke.
\newblock Prompt compression with context-aware sentence encoding for fast and
  improved llm inference.
\newblock In \emph{Proceedings of the AAAI Conference on Artificial
  Intelligence}, volume~39, pp.\  24595--24604, 2025.

\bibitem[Mu et~al.(2023)Mu, Li, and Goodman]{mu2023learning}
Jesse Mu, Xiang Li, and Noah Goodman.
\newblock Learning to compress prompts with gist tokens.
\newblock \emph{Advances in Neural Information Processing Systems},
  36:\penalty0 19327--19352, 2023.

\bibitem[Nagle et~al.(2024)Nagle, Girish, Bondaschi, Gastpar, Makkuva, and
  Kim]{nagle2024fundamental}
Alliot Nagle, Adway Girish, Marco Bondaschi, Michael Gastpar, Ashok~Vardhan
  Makkuva, and Hyeji Kim.
\newblock Fundamental limits of prompt compression: A rate-distortion framework
  for black-box language models.
\newblock \emph{Advances in Neural Information Processing Systems},
  37:\penalty0 94934--94970, 2024.

\bibitem[Ong et~al.(2025)Ong, Almahairi, Wu, Chiang, Wu, Gonzalez, Kadous, and
  Stoica]{ong2025routellm}
Isaac Ong, Amjad Almahairi, Vincent Wu, Wei-Lin Chiang, Tianhao Wu, Joseph~E
  Gonzalez, Mohammed Kadous, and Ion Stoica.
\newblock Routellm: Learning to route llms from preference data.
\newblock In \emph{International Conference on Learning Representations},
  volume 2025, pp.\  34433--34448, 2025.

\bibitem[Pan et~al.(2024)Pan, Wu, Jiang, Xia, Luo, Zhang, Lin, R{\"u}hle, Yang,
  Lin, et~al.]{pan2024llmlingua}
Zhuoshi Pan, Qianhui Wu, Huiqiang Jiang, Menglin Xia, Xufang Luo, Jue Zhang,
  Qingwei Lin, Victor R{\"u}hle, Yuqing Yang, Chin-Yew Lin, et~al.
\newblock Llmlingua-2: Data distillation for efficient and faithful
  task-agnostic prompt compression.
\newblock In \emph{Findings of the Association for Computational Linguistics:
  ACL 2024}, pp.\  963--981, 2024.

\bibitem[Rau et~al.(2024)Rau, D{\'e}jean, Chirkova, Formal, Wang, Clinchant,
  and Nikoulina]{rau2024bergen}
David Rau, Herv{\'e} D{\'e}jean, Nadezhda Chirkova, Thibault Formal, Shuai
  Wang, St{\'e}phane Clinchant, and Vassilina Nikoulina.
\newblock Bergen: A benchmarking library for retrieval-augmented generation.
\newblock In \emph{Findings of the Association for Computational Linguistics:
  EMNLP 2024}, pp.\  7640--7663, 2024.

\bibitem[Robertson \& Zaragoza(2009)Robertson and
  Zaragoza]{robertson2009probabilistic}
Stephen Robertson and Hugo Zaragoza.
\newblock The probabilistic relevance framework: Bm25 and beyond.
\newblock \emph{Foundations and trends{\textregistered} in information
  retrieval}, 4\penalty0 (1-2):\penalty0 1--174, 2009.

\bibitem[Tan et~al.(2023)Tan, Li, Rodriguez, James, Lin, Halevy, and
  Yih]{tan2023reimagining}
Wang-Chiew Tan, Yuliang Li, Pedro Rodriguez, Richard James, Xi~Victoria Lin,
  Alon Halevy, and Wen-tau Yih.
\newblock Reimagining retrieval augmented language models for answering
  queries.
\newblock In \emph{Findings of the Association for Computational Linguistics:
  ACL 2023}, pp.\  6131--6146, 2023.

\bibitem[Trivedi et~al.(2022)Trivedi, Balasubramanian, Khot, and
  Sabharwal]{trivedi2022musique}
Harsh Trivedi, Niranjan Balasubramanian, Tushar Khot, and Ashish Sabharwal.
\newblock {MuSiQue}: Multihop questions via single-hop question composition.
\newblock \emph{Transactions of the Association for Computational Linguistics},
  10:\penalty0 539--554, 2022.

\bibitem[Wang et~al.(2026)Wang, Suresh, Zhang, More, Jurayj, Farajtabar,
  Khashabi, and Nalisnick]{wang2026conformal}
Xi~Wang, Anushri Suresh, Alvin Zhang, Rishi More, William Jurayj, Mehrdad
  Farajtabar, Daniel Khashabi, and Eric Nalisnick.
\newblock Conformal thinking: Risk control for reasoning on a compute budget.
\newblock In \emph{Forty-third International Conference on Machine Learning},
  2026.

\bibitem[Xu et~al.(2024)Xu, Shi, and Choi]{xu2024recomp}
Fangyuan Xu, Weijia Shi, and Eunsol Choi.
\newblock Recomp: Improving retrieval-augmented lms with context compression
  and selective augmentation.
\newblock In \emph{International Conference on Learning Representations},
  volume 2024, pp.\  43478--43502, 2024.

\bibitem[Yang et~al.(2018)Yang, Qi, Zhang, Bengio, Cohen, Salakhutdinov, and
  Manning]{yang2018hotpotqa}
Zhilin Yang, Peng Qi, Saizheng Zhang, Yoshua Bengio, William Cohen, Ruslan
  Salakhutdinov, and Christopher~D Manning.
\newblock Hotpotqa: A dataset for diverse, explainable multi-hop question
  answering.
\newblock In \emph{Proceedings of the 2018 conference on empirical methods in
  natural language processing}, pp.\  2369--2380, 2018.

\bibitem[Yue et~al.(2025)Yue, Zhuang, Bai, Hui, Jagerman, Zeng, Qin, Wang,
  Wang, and Bendersky]{yue2025inference}
Zhenrui Yue, Honglei Zhuang, Aijun Bai, Kai Hui, Rolf Jagerman, Hansi Zeng,
  Zhen Qin, Dong Wang, Xuanhui Wang, and Michael Bendersky.
\newblock Inference scaling for long-context retrieval augmented generation.
\newblock In \emph{International Conference on Learning Representations},
  volume 2025, pp.\  72914--72938, 2025.

\bibitem[Zhang et~al.(2025)Zhang, Liu, Xiao, Shao, Ye, and Dou]{zhang2025long}
Peitian Zhang, Zheng Liu, Shitao Xiao, Ninglu Shao, Qiwei Ye, and Zhicheng Dou.
\newblock Long context compression with activation beacon.
\newblock In \emph{International Conference on Learning Representations},
  volume 2025, pp.\  101932--101948, 2025.

\bibitem[Zhang et~al.(2024)Zhang, Zhang, Pang, Zheng, and
  Zheng]{zhang2024adacomp}
Qianchi Zhang, Hainan Zhang, Liang Pang, Hongwei Zheng, and Zhiming Zheng.
\newblock Adacomp: Extractive context compression with adaptive predictor for
  retrieval-augmented large language models.
\newblock \emph{arXiv preprint arXiv:2409.01579}, 2024.

\bibitem[Zhao et~al.(2026)Zhao, Liu, Tang, Liu, Chen, Zhang, Yuan, Xiao, Zhu,
  Su, et~al.]{zhao2026poc}
Runsong Zhao, Shilei Liu, Jiwei Tang, Langming Liu, Haibin Chen, Weidong Zhang,
  Yujin Yuan, Tong Xiao, Jingbo Zhu, Wenbo Su, et~al.
\newblock Poc: Performance-oriented context compression for large language
  models via performance prediction.
\newblock \emph{arXiv preprint arXiv:2603.19733}, 2026.

\bibitem[Zhao et~al.(2025)Zhao, Li, Zhao, Qi, and Guoming]{zhao2025dac}
Yi~Zhao, Zuchao Li, Hai Zhao, Baoyuan Qi, and Liu Guoming.
\newblock Dac: A dynamic attention-aware approach for task-agnostic prompt
  compression.
\newblock In \emph{Proceedings of the 63rd Annual Meeting of the Association
  for Computational Linguistics (Volume 1: Long Papers)}, pp.\  19395--19407,
  2025.

\bibitem[Zheng et~al.(2025)Zheng, Zhang, Zhang, Lin, Lu, Yu, Liu, Zhou, and
  Lin]{zheng2025processbench}
Chujie Zheng, Zhenru Zhang, Beichen Zhang, Runji Lin, Keming Lu, Bowen Yu,
  Dayiheng Liu, Jingren Zhou, and Junyang Lin.
\newblock Processbench: Identifying process errors in mathematical reasoning.
\newblock In \emph{Proceedings of the 63rd Annual Meeting of the Association
  for Computational Linguistics (Volume 1: Long Papers)}, pp.\  1009--1024,
  2025.

\end{thebibliography}
\end{document}